\documentclass{article} 
\newif\ifpreprint
\preprintfalse   

\usepackage{arxiv_conference,times}

\usepackage{amsmath,amsfonts,bm}

\def\eqref#1{equation~\ref{#1}}

\def\1{\bm{1}}

\DeclareMathAlphabet{\mathsfit}{\encodingdefault}{\sfdefault}{m}{sl}
\SetMathAlphabet{\mathsfit}{bold}{\encodingdefault}{\sfdefault}{bx}{n}

\usepackage[utf8]{inputenc} 
\usepackage[T1]{fontenc}    
\usepackage{hyperref}       
\usepackage{url}            
\usepackage{booktabs}       
\usepackage{amsfonts}       
\usepackage{nicefrac}       
\usepackage{microtype}      
\usepackage[table]{xcolor}

\usepackage{graphicx}
\usepackage{amsmath}
\usepackage{amssymb}

\usepackage{listings}
\usepackage{mwe} 
\usepackage{makecell}
\usepackage{color, colortbl}
\usepackage[normalem]{ulem} 
\usepackage{algorithm}
\usepackage{algorithmic}

\usepackage{wrapfig}
\usepackage{caption}
\usepackage{pifont} 
\usepackage{multirow}
\usepackage{booktabs}
\usepackage{float}

\usepackage{chngpage}
\usepackage{wrapfig}
\usepackage{adjustbox}
\usepackage{comment}
\usepackage{color}

\usepackage{listings}

\usepackage{bm}
\usepackage[capitalize]{cleveref}

\usepackage[toc]{appendix}
\usepackage{etoc}
\usepackage{minitoc}
\usepackage{mathtools}

\usepackage{amsthm}

\theoremstyle{definition}

\theoremstyle{remark}

\usepackage{tikz}
\usetikzlibrary{
    arrows.meta,
    calc,
    positioning,
    decorations.pathreplacing,
    fit,
    shapes.geometric
}
\usepackage{placeins}
\usepackage{subcaption}
\crefname{section}{Sec.}{Secs.}
\Crefname{section}{Section}{Sections}
\Crefname{table}{Table}{Tables}
\crefname{table}{Tab.}{Tabs.}
\etocsettocstyle{\section*{Appendix}}{}

\definecolor{Gray}{gray}{0.9}
\definecolor{ImportantColor}{rgb}{0.63, 0.79, 0.95}
\newcolumntype{g}{>{\columncolor{ImportantColor}}c}
\newcolumntype{?}{!{\vrule width 1pt}}
\def\imw#1#2{\includegraphics[width=#2\linewidth]{#1.png}}

\newcommand{\tb}[3]{\setlength{\tabcolsep}{#2mm}\begin{tabular}{#1}#3\end{tabular}}

\graphicspath{
{figs/},
}

\newcommand*{\belowrulesepcolor}[1]{%
  \noalign{%
    \kern-\belowrulesep 
    \begingroup 
      \color{#1}%
      \hrule height\belowrulesep 
    \endgroup 
  }%
} 
\newcommand*{\aboverulesepcolor}[1]{%
  \noalign{%
    \begingroup 
      \color{#1}%
      \hrule height\aboverulesep 
    \endgroup 
    \kern-\aboverulesep 
  }%
}

\definecolor{codegreen}{rgb}{0,0.6,0}
\definecolor{codegray}{rgb}{0.5,0.5,0.5}
\definecolor{codepurple}{rgb}{0.58,0,0.82}
\definecolor{backcolour}{rgb}{0.95,0.95,0.92}

\lstdefinestyle{mystyle}{
    backgroundcolor=\color{backcolour},   
    commentstyle=\color{codegreen},
    keywordstyle=\color{magenta},
    numberstyle=\tiny\color{codegray},
    stringstyle=\color{codepurple},
    basicstyle=\ttfamily\footnotesize,
    breakatwhitespace=false,         
    breaklines=true,                 
    captionpos=b,                    
    keepspaces=true,                 
    numbers=left,                    
    numbersep=5pt,                  
    showspaces=false,                
    showstringspaces=false,
    showtabs=false,                  
    tabsize=2
}

\usepackage[nottoc]{tocbibind}
\usepackage{minitoc}
\usepackage{bbm}
\usepackage{etoolbox}

\ifpreprint
  \iclrfinalcopy  
  \AtBeginDocument{%
    \apptocmd{\maketitle}
      {\fancyhead{}\lhead{Preprint}}
      {}{\PackageWarning{preamble}{Could not patch \string\maketitle}}%
  }
\fi

\newcommand{\benchmark}{ADYTON}
\newcommand{\benchmarkfull}{\underline{A}rena of \underline{D}eformable d\underline{Y}namics in \underline{T}emporal \underline{O}bject \underline{N}exus}
\newcommand{\method}{DELPHI}
\newcommand{\methodfull}{ \underline{DE}formable dynamics \underline{L}earned via vision-conditioned \underline{P}redictive \underline{H}igh-fidelity \underline{I}mplicit fields}

\author{%
  Li-Xuan Peng\textsuperscript{1,$\ast$} \quad
  Po Yi Wu\textsuperscript{2,$\dagger$} \quad
  Yu-Tsen Tsai\textsuperscript{2,$\dagger$} \quad
  Tsung Wei Ke\textsuperscript{2,$\ddagger$} \quad
  Min Sun\textsuperscript{1,$\ddagger$} \\
  \normalfont\textsuperscript{1}Dept. of Electrical Engineering, National Tsing Hua University, Taiwan \\
  \textsuperscript{2}Dept. of Computer Science and Information Engineering, National Taiwan University, Taiwan
}
\makeatletter
\g@addto@macro\@thanks{%
  \def\@thefnmark{\ast}%
  \@footnotetext{Corresponding author. \quad
    $^{\dagger}$Equal contribution. \quad
    $^{\ddagger}$Equal advising.}}
\makeatother

\title{Beyond the Visible: Learning Dense 4D Motion in Contact-Rich Deformable Worlds}

\begin{document}

\maketitle

\etocdepthtag.toc{mtchapter}
\etocsettagdepth{mtchapter}{subsection}
\etocsettagdepth{mtappendix}{none}
\faketableofcontents

 \begin{figure}[th]
  \centering
  \includegraphics[width=\linewidth]{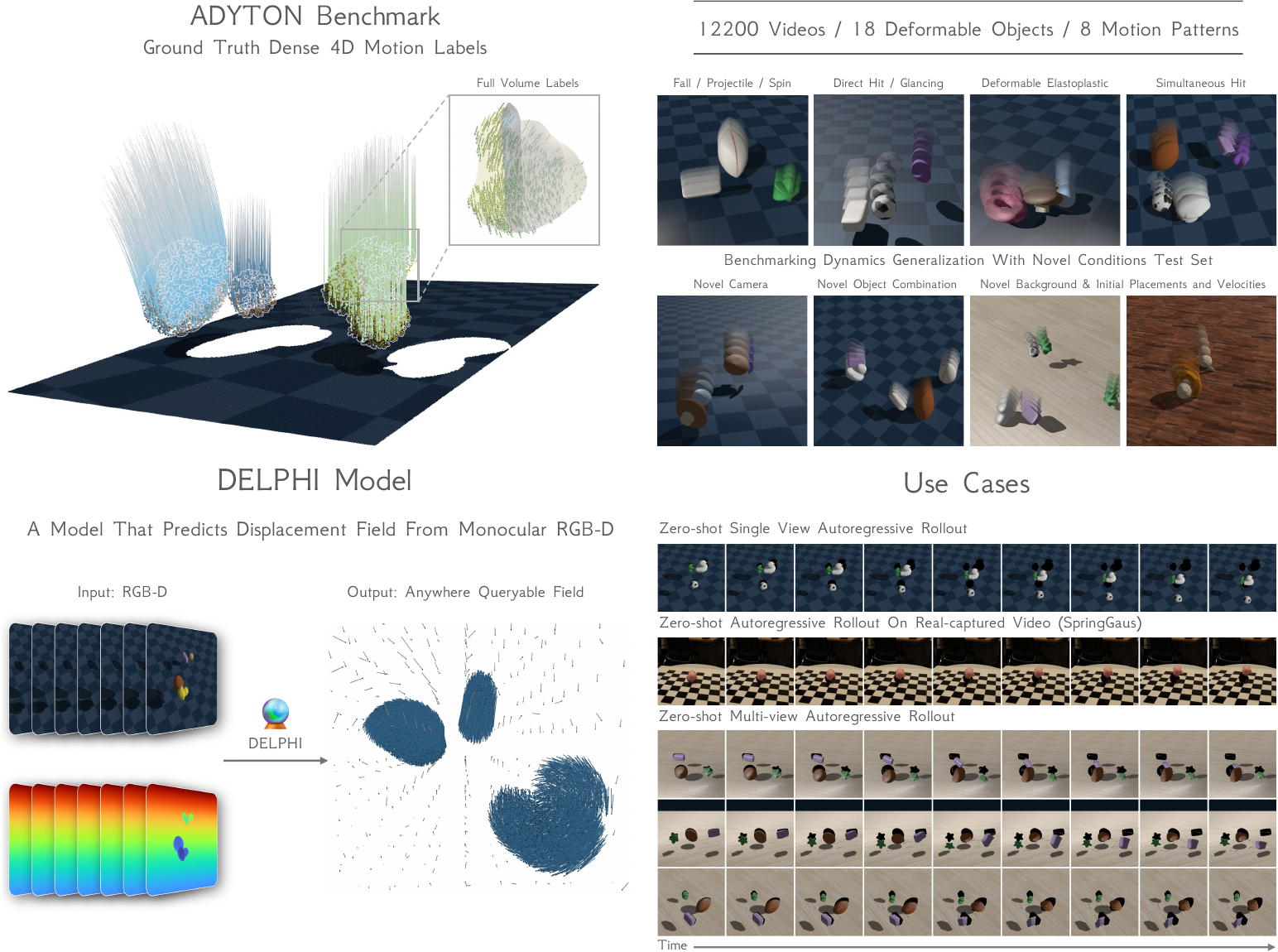}
  \caption{Overview of our contributions: ADYTON serves as a novel 4D dense motion benchmark; DELPHI as a novel method to learn 4D dense motion through monocular RGB-D videos.}
  \label{fig:teaser}
\end{figure}
\begin{abstract}
\label{abstract}

Predicting 4D dynamics of deformable objects from vision is limited by datasets lacking dense volumetric motion labels and by point-based methods that cannot predict beyond sensor-observed surfaces. We introduce \benchmarkfull{} (\benchmark{}), a large-scale physics-simulated benchmark with ground-truth material-point trajectories throughout the full 3D volume across ten categories of contact-rich deformable interactions, with systematic generalization tests. We propose \methodfull{} (\method{}), a vision-conditioned implicit displacement field that decouples spatial queries from input geometry, enabling amodal prediction from monocular RGB-D. On \benchmark{}, \method{} matches the strongest baselines on visible surfaces while extending to unobserved regions with negligible degradation, whereas baselines collapse once denied the privileged correspondence that real sensors cannot provide. These results suggest continuous field representations are a more principled foundation for learned 4D dynamics. Project page: \url{https://alexpeng517.github.io/DELPHI/}

\end{abstract}

\section{Introduction}
\label{introduction}

Dynamics modeling, the capability of predicting future outcomes, is central to general intelligence.  It enables machines to plan optimally in response to novel circumstances and learn new skills efficiently in the physical world~\citep{ha2018world,lecun2022path}.  This paper focuses on modeling 4D motions of entities\footnote{Entity takes different forms.  It may refer to a particle, a piece of matter, a part or an object instance.} in the scene~\citep{li2018learning}.  Such representations offer direct physical interpretation, thereby effectively support downstream physical tasks like robotics~\citep{liu2025geometry}.  While physics simulation can derive precise 4D motions~\citep{li2026physics}, applying such approaches at scale is costly: simulation requires identifying material properties in advance~\citep{jiang2016material}, but the process involves laborious sensor calibration and human supervision~\citep{si2024difftactile}.  

Learning-based 4D dynamics models (L4DMs) have emerged as promising alternatives. L4DMs \textit{implicitly} solve the identification problem from past observations~\citep{kovachki2023neural,lu2021learning}, avoiding manual calibration~\citep{raissi2019physics}.  L4DMs also admit general input modality such as videos or point clouds~\citep{huang2026pointworld}, allowing themselves to scale with the availability of visual datasets.  However, existing datasets lack either diverse motion data or high-quality motion labels, both are needed for supervising L4DMs.  Some datasets leverage simulation to produce ground-truth labels, but primarily consider rigid-body motions and overlook deformable dynamics~\citep{greff2021kubric,zheng2023point}.
Others increase dynamics diversity by capturing videos of interacting deformable objects~\citep{zhong2024reconstruction}, but videos lack ground-truth motion labels and autonomous annotation tools like 3D tracking~\citep{karaev2025cotracker3} remains fragile under occlusion.
Beyond data, the lack of rigorous evaluation protocols presents another challenge for L4DMs.  Current protocols evaluate only motions of visible surface points, ignoring those inside objects or on occluded surfaces~\citep{jiang2025phystwin}.  They also lack scrutiny over dynamics modeling along individual dimensions, such as motion patterns or object combinations.  Without proper datasets and rigorous evaluation, recent L4DMs fails to model complex, real-world dynamics~\citep{zhang2025pgnd}.

We introduce \benchmarkfull{} (\benchmark{}), a simulation benchmark that provides both a large-scale dataset of non-rigid motion trajectories and a principled evaluation protocol for 4D dynamics modeling. \benchmark{} uses a state-of-the-art simulator~\citep{Genesis} to generate scenes of richly interacting objects and renders them into high-fidelity RGB-D videos. The dataset covers ten types of object interactions spanning contact-free motion, collision, and elastoplastic deformation, with each scene varying in object shapes, textures, material parameters, and the number of objects, ensuring both visual and dynamics diversity. For evaluation, \benchmark{} measures 4D point motions throughout the entire 3D volume. This assesses 4D dynamics modeling more faithfully than surface-only evaluations.  Finally, \benchmark{} evaluates the generalizability in dynamics modeling along three axes: initial conditions, object combinations, and background appearance, each with a held-out test set.

While \benchmark{} enables systematic study of 4D dynamics modeling, key design choices for L4DMs remain underexplored.  Common approaches model motions of \textit{surface points}~\citep{whitney2023learning,huang2026pointworld}, extracted from RGB-D videos and represented as back-projected pixel maps.  Although this design is conceptually simple and enables direct integration with vision foundation models~\citep{wang2024dust3r,wu2024ptv3}, it tightly couples each output motion to an input sample. The simulation granularity of these methods is limited since the computational cost scales fast with the number of input points. In contrast, \textit{neural flow fields}~\citep{niemeyer2019occupancy} offer a more efficient framework: motion is defined as a function over 3D space and can be queried at any position, decoupled from the input samples.  Field-based representations are also general, closely aligned with the continuum description in physics.

We propose \methodfull{} (\method{}), a field-based L4DM that takes a monocular RGB-D video as input and predicts a continuous displacement field.  It parameterizes the field with visual tokens extracted from the input video, where the motion of individual queried position is retrieved via cross attention~\citep{vaswani2017attention}, enhanced by learned spatial biases.  \method{} features four properties: (1) it operates on the most general monocular RGB-D input, (2) its output is queryable at arbitrary resolution independent of the input geometry, (3) its inference is highly parallelizable, as predictions at any position is independent of others, and (4) it naturally extends to amodal prediction beyond visible surfaces.

We evaluate \method{} on \benchmark{} benchmark.  While \method{} matches the strongest baselines on visible-surface motion, it additionally predicts amodal motion, an unique capability only field-based representation can achieve. \method{} also handles long-horizon dynamics modeling: given an initial video, it autoregressively rolls out 4D motions by alternating between dynamics prediction and video rendering.  Finally, \method{} trained with synthetic data generalizes to real-world dynamics on Spring-Gaus~\citep{zhong2024springgaus}: without fine-tuning, it predicts dynamics more accurately than models trained on real data only.  

Our contributions are twofold.  First, we introduce \benchmark{}, a benchmark for 4D dynamics modeling with dense motion labels across contact-rich, deformable scenes.  It scrutinizes an L4DM's performance along individual axes of initial conditions, object combinations and background appearance.  Second, we propose \method{}, a field-based L4DM that enables full-volume, autoregressive motion prediction from monocular RGB-D input.  This capability transfers directly to real-world dynamics.

\section{Problem Formulation in 4D Dynamics Modeling}

We formulate dynamics modeling as a task of predicting future 4D point motions from past observations of the dynamic scene.  We produce point-wise displacements as ground-truth motion labels with physics simulation, generating scenes with diverse dynamics from a fixed set of objects.  After training, we evaluate the model's performance along individual axes of initial conditions, object combinations and background appearance.  We leave modeling of unseen objects as future work.
In the followings, we describe the generation of ground-truth motions and the formulation of L4DMs.

\noindent\textbf{Point-wise displacements as motion labels.}
To obtain ground-truth motions, we assume that the scene is composed of continuum objects~\citep{lemaitre1994mechanics}.  Their dynamics are governed by an underlying velocity field that induces a well-posed flow map\footnote{We assume the velocity field is sufficiently regular, such that the induced dynamical system admits unique, non-intersecting particle trajectories, establishing an one-to-one correspondence of points over time}~\citep{jiang2016material}.  With the velocity field, we derive displacements of points in the scene for supervising L4DMs.  Let $\mathbf{v}_k : \mathbb{R}^3 \times \mathbb{R} \to \mathbb{R}^3$ denote the underlying velocity field associated with scene $k$.  The trajectory $\xi_k: \mathbb{R} \to \mathbb{R}^3$ passing through position $x \in \mathbb{R}^3$ at time $t$ satisfies the initial-value problem, given field $\mathbf{v}_k$ and time interval $\Delta t$:
\begin{equation}
    \dot{\xi}_k(s) = \mathbf{v}_k \bigl(\xi_k(s), s\bigr),
    \qquad
    \xi_k(t) = x,
    \qquad
    s \in [t, t + \Delta t].
    \label{eq:ivp}
\end{equation}
In this paper, we interchangeably refer $x$ to either a position or a point, since the position is occupied by the point.  From Eqn.~\ref{eq:ivp}, we derive the displacement field $\Phi_k$ of all points in the scene by integrating the ordinary differential equation (ODE) of the velocity field:
\begin{equation}
    \Phi_k(x)
    \coloneqq
    \int_{t}^{t + \Delta t} \mathbf{v}_i\bigl(\xi_k(s), s\bigr) ds = \xi_k(t + \Delta t) - x.
    \label{eq:true_displacement}
\end{equation}
We obtain point-wise displacements from $\Phi_k$ and supervise L4DMs with such labels.

\noindent\textbf{Learning-based dynamics models.}
An L4DM learns to approximate future point-wise displacements conditioned on past observations of the dynamics scene.  Concretely, it trains a neural network $\mathcal{G}_\theta$ with parameter $\theta$ on multiple scenes, that takes as input visual observations $\mathbf{o}_k$ and outputs point-wise displacements of each scene $k$.  Based on whether input observations couple with output motions, we separate L4DMs into two forms.  The first form models a subset of point-wise displacements, corresponding to the input observations.  It writes as: $\mathcal{G}_\theta(\mathbf{o}_k)=\{\Phi_k(x) \mid x \in X(\mathbf{o}_k)\}$ with function $X$ mapping observations $\mathbf{o}_k$ to the set of corresponding points in scene $k$.  Because this framework is conceptually simple and easy to train, it is the most commonly adopted form of L4DMs~\citep{whitney2023learning,huang2026pointworld}.

The second takes a more general form modeling the displacement field function directly: $\mathcal{G}_\theta(\mathbf{o}_k)\longmapsto\Phi_k$.  This brings multiple advantages.  The output continuous displacement field offers direct physical interpretation for contact detection and deformation analysis, and also complete spatial reasoning for predicting occupancy and motions under occlusion.  Meanwhile, field-based approaches support modeling dynamics at any resolution, even with low-resolution input data.  This reduces overall computational overhead.  Motivated by these observations, we propose a field-based L4DM---\method{}, and systematically compare it against other baselines for 4D dynamics modeling.


\section{Related Work}

\noindent\textbf{Learning-Based 4D Dynamics Models.}
L4DMs predict future object motion from observed scene context and differ in how they represent dynamics.
\emph{Scene-flow-based} models~\citep{karhade2025any4d} and reconstruction methods~\citep{wang2025vggt} estimate motion and structure over observed frames.
\emph{Point-based} models~\citep{whitney2024vpd,whitney2025hdvpd,huang2025particleformer,huang2026pointworld} evolve particle states by scalable point backbones~\citep{wu2024ptv3,wu2025sonata}.
\emph{Graph-based} models~\citep{battaglia2016interactionnets,li2018learning,sanchez2020learning} learn relational interactions between nodes.
\emph{Field-based} models represent motion as spatial functions, such as grid velocities interpolated onto particles~\citep{zhang2025pgnd} or coupled velocity and surface fields~\citep{sang2025implicitsurfdef}.

\noindent\textbf{Simulation- and Optimization-Based Models.}
Other methods retain explicit physics or optimize per-scene dynamics.
\emph{Physics-integrated} methods~\citep{kair2024neuralclothsim,gaur2026neuralgarsim,yu2023hyfluid,xie2023physgaussian} couple learned representations with thin-shell, fluid, or continuum simulation;
\emph{system-identification} methods~\citep{li2023pacnerfphysicsaugmentedcontinuum,liu2026mosiv,jiang2025phystwin} recover geometry and physical parameters from observed motion;
and \emph{rendering-based} methods~\citep{lei2025mosca,li2025freegave,wu20244d} fit Gaussian motion or velocity fields to video.
These priors come at the cost of simulator-specific assumptions or per-scene optimization. Our feed-forward model, trained on \benchmark{}, predicts spatially queryable dynamics across scenes without test-time optimization.

\begin{table}[!h]
\centering
\caption{\textbf{Left:}ADYTON compared with previous dataset; \textbf{Right:} ADYTON motion pattern statistics.}
\label{tab:benchmark}
\begin{minipage}[c]{0.72\linewidth}
\centering
\resizebox{\textwidth}{!}{
\tb{@{}l|ccc@{}}{1.0}{
\toprule
Dataset & Object property & Motion label & Domain \\
\midrule
Physion++~\citep{tung2023physion++} & Rigid body & surface & sim \\
Kubric~\citep{greff2022kubric} & Rigid body & surface & sim \\
PointOdyssey~\citep{zheng2023pointodyssey} & Articulated objects & surface & sim \\
Spring-Gaus~\citep{zhong2024springgaus} & Deformable objects & N/A & real \\
PhysTwin~\citep{jiang2025phystwin} & Deformable objects & surface & real \\
\benchmark{} (ours) & Deformable objects & object volume & sim\\
\bottomrule
}
}
\end{minipage}
\hfill
\begin{minipage}[c]{0.25\linewidth}
\centering
\includegraphics[width=\linewidth]{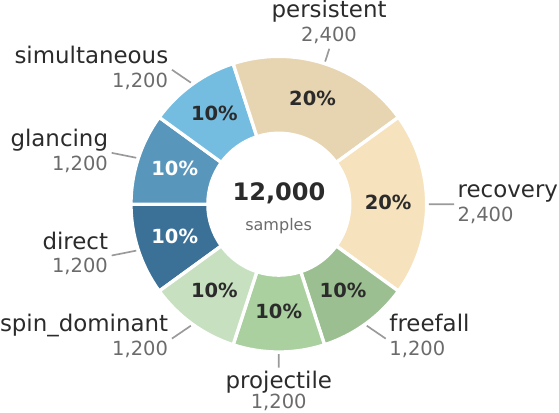}
\end{minipage}
\end{table}

\section{\benchmark{} Benchmark Setup}
\label{sec:benchmark}

In contrast to physics simulator customizing individual materials, we aim to learn a dynamics model capturing diverse dynamics across materials and scenes.  However, training an L4DM requires diverse motion data and high-quality motion labels, both are yet fully provided by existing datasets.  Meanwhile, faithful assessment of an L4DM needs to dissect the model's performance along individual dimensions, which is yet supported by current benchmarks.  To bridge the gap, we introduce \benchmark{}, a new simulation benchmark that presents a large-scale dataset and rigorous evaluation protocols for 4D dynamics modeling.  Table~\ref{tab:benchmark} summarizes the comparison against existing datasets.

\benchmark{} constructs the dataset in three principles.  First, \benchmark{} enriches interacting dynamics by covering a wide range of object materials and motion patterns.  It is built from 18 objects (9 categories) spanning elastic and elastoplastic materials, with motions organized into 10 patterns across three families: contact-free motion, collision, and large elastoplastic deformation.  Moreover, object combinations such as co-occurrence patterns, and interactions such as initial positions or velocities, are all randomized per scene.  This design not only enhances diversity of dynamics thereby preventing overfitting particular ones, but also supports analysis along the corresponding dimensions.

Second, \benchmark{} produces high-quality motion labels by simulating scenes with ~\cite{Genesis}, a physics simulator built on the material point method~\citep{jiang2016material} for non-rigid dynamics.  Within each scene, points are sampled throughout the entire object volume, including visible surfaces, occluded surfaces, and object interiors.  These points are tracked with physics simulation, resulting in precise and corresponded motion labels, uniformly covered across the object's 3D volume.

Third, \benchmark{} renders a monocular RGB-D video with a static camera while introducing strong domain randomization for each scene.  Specifically, \benchmark{} randomizes the camera placement, the scene lighting and the floor texture.  This prevents L4DMs from relying on incidental visual clues, but focuses on features relevant to dynamics modeling.

\benchmark{} constructs held-out test sets to evaluate an L4DM's performance along three dimensions: novel object combinations (disjoint co-occurrence sets), novel initial-motion conditions, and novel background appearance (photorealistic floors unseen during training). The objects occurring in the test set are sampled from those seen during training.  In this paper, we focus on
studying whether L4DMs can extrapolate to unseen object compositions. We leave modeling dynamics of entirely unseen novel objects as future work.

In summary, \benchmark{} comprises 12,200 dynamics scenes (10,000 train / 2,200 test), each consisting of a monocular RGB-D video captured by a static camera together with dense, full volume point-wise displacements, described in camera coordinates. Full details on object materials, motion pattern definitions, and split
construction are provided in Appendix~B. 

 \begin{figure}[t]
  \centering
  \includegraphics[width=\linewidth]{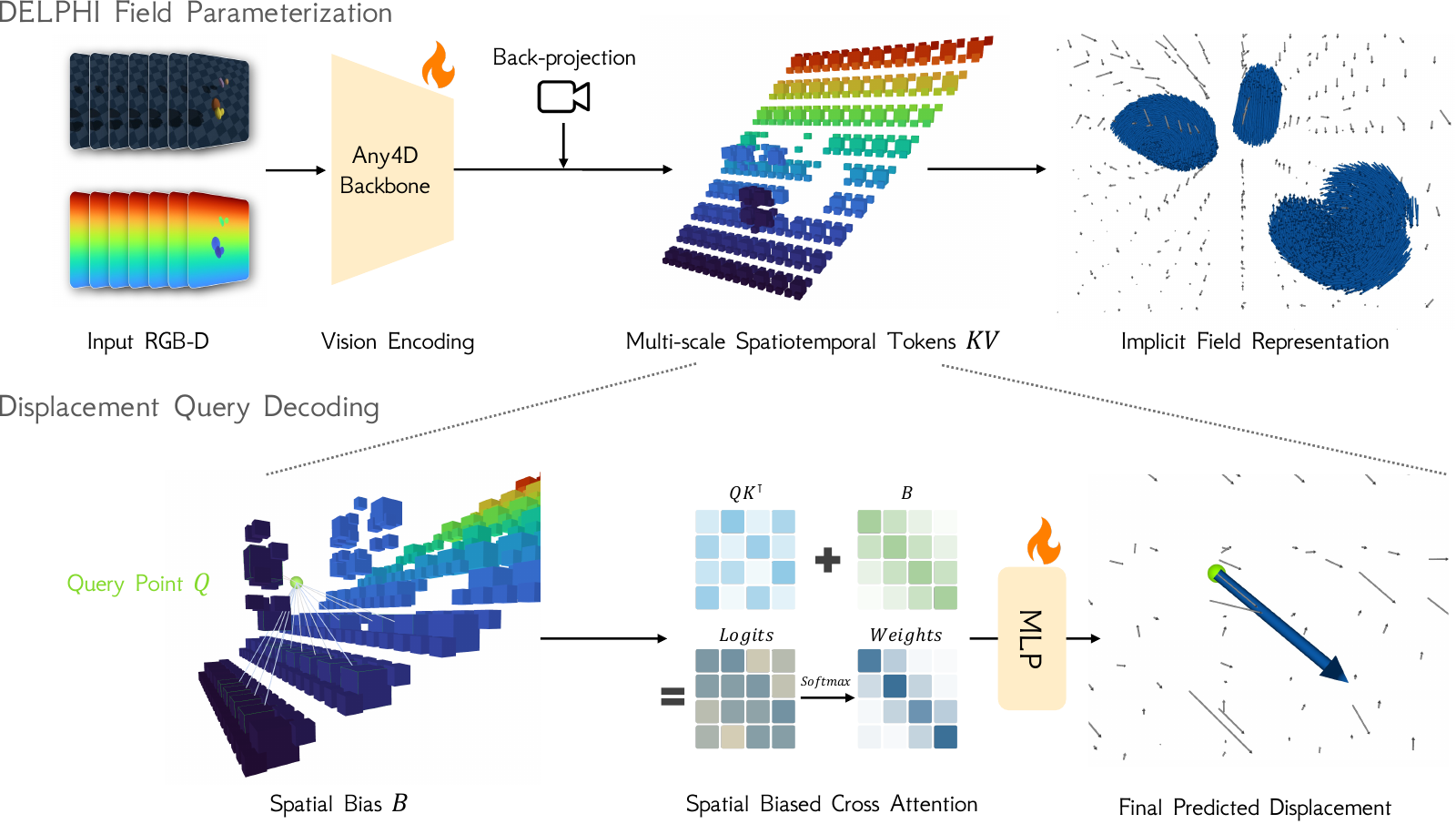}
  \caption{Overview of our proposed \method{} architecture. \method{} back-projects the visual tokens and modulate point query with spatial attention bias to predict the displacements.}
  \label{fig:architecture}
\end{figure}

\section{\method{}: a video-to-field Learning-based 4D Dyanmics Models}
\label{sec:method}

We introduce \method{}, an L4DM for modeling 4D dynamics across diverse materials and scenes.  The model takes a monocular RGB-D video as input, and outputs an implicit displacement field that describes motions of all points over the entire 3D volume. This enables high-resolution and spatially complete 4D dynamics modeling from low-resolution inputs, covering point motions on the visible surfaces, occluded surfaces, and even within object interior.  
Notably, while camera extrinsics are known in \benchmark{}, \method{} expresses all motions and locations in the current camera's coordinate system.  This avoids camera calibration when applying the framework to other datasets without known camera poses. Fig.~\ref{fig:architecture} shows an overview of the framework.

\subsection{Model Architecture}
\label{subsec:model_arch}

Inspired by scene representation transformers~\citep{sajjadi2022srt,zhang2025d4rt}, we parameterize the output implicit displacement field with a set of visual tokens extracted from the input video, where the motion of individual queried position is retrieved via cross attention~\citep{vaswani2017attention}. 

\noindent\textbf{Representing the implicit field as video visual tokens.}
We leverage the rich spatial understanding from pre-trained vision foundation models to parameterize the output displacement field.  This allows us to accommodate a wide range of vision models with varying designs, without the need for modulating individual architectures.  \method{} uses Any4D~\citep{karhade2025any4d}, that is pretrained on diverse 4D reconstruction tasks thereby encodes rich geometric, motion, and temporal cues relevant to dynamic scene understanding.  Let $\mathbf{o}_k = \left( I_{t-h}, D_{t-h}, \cdots, I_{t}, D_{t} \right)$ denote a past monocular RGB-D video of a dynamic scene $k$, where $I_s$ and $D_s$ are the RGB image and depth map at time $s$, $t$ is the current time, and $h$ is the history length.  From the video, we extract visual features per frame, and concatenate them over the horizon, resulting in a set of visual tokens $F_k=(f_{t-h}^1,f_{t-h}^2, \dots,f_{t}^m)=\mathrm{Any4D}(I_{t-h}, \dots, I_t)$, where $f_s^i$ denotes the $i$-th visual features at time $s$.

\noindent\textbf{Retrieving point motions via cross-attention.}
For each point over 3D space, \method{} retrieves its motions by independently querying the output field with the point's position.  This enables input-output decouplings, and makes the inference of a motion field highly parallelizable.  Given a query position $x$, we first encode $x$ with a lightweight MLP into a query token $q = \mathrm{MLP}(x)$, then decode it into a displacement vector by cross-attending to all visual tokens of the input video.  The output displacement of the point in scene $k$ is computed as $\mathcal{G}_\theta(\mathbf{o}_k)(x) = \mathrm{MLP}(\mathrm{CrossAttn}(q, F_k))$, where $\mathcal{G}_\theta$ denotes \method{} with parameter $\theta$.

\noindent\textbf{Relative spatial attention bias.}
Typical attentions are driven purely by feature similarity between visual tokens and the query token.  A query may latch onto salient tokens anywhere in the scene rather than those actually cover the query point.  Motivated by the observation that the input RGB-D video already tells us where every token lives in 3D, we use such information to bias each query's attention toward visual tokens that are close to it in space.  Concretely, we modulate the attention weight between a query token and a visual token based on their spatial relationships.  We obtain each visual token's location using the centroid of back-projected patch, and calculate the offset between the query's position and the visual token's location.  The offset is converted into a scalar using a Fourier feature mapping~\citep{tancik2020fourier} and an MLP, then injected into the attention weight.

Let $x$ be the position of query $q$ and $p^i_s$ be the location of the $i$-th visual token $f^i_s$ at time $s$, their attention weight is written as:
$\operatorname{softmax}\left(\frac{q^{\top}f^i_s}{\sqrt{d}} + \phi\!\big(\gamma(x - p^i_s)\big)\right)$
, with a Fourier feature mapping $\gamma$ and an MLP $\phi$.  Notably, because the attention considers both the distance and the direction among the query and each visual token, it learns to discover geometric priors well suited to individual dynamics patterns.  For example, attending regions below a falling object or in front of a sliding object can better capture the context of these motions than attending to other regions.

\noindent\textbf{Multi-scale visual tokens.}
Although biasing attentions toward nearby regions help the dynamics model to reason neighboring-object interaction and predict motions within an object more coherently, the model becomes nearsighted and therefore loses the capability of anticipating motions in the far future, that requires reasoning the global context.  To address this, we propose to extract fine-to-coarse visual tokens capturing contexts of the dynamics scene at different granularity, and let the query cross-attend to these tokens with spatial biases.  We generate coarse visual tokens by aggregating fine tokens with average pooling.  Each coarse token's location is the centroid of back-projected pixels within the image patch, unionized from those of the corresponding fine tokens. Empirical results show adopting multi-scale visual tokens can enhance efficiency for dynamics predictions.

We optimize \method{} to minimize the L2 distance between the predicted and the ground-truth displacements.  Since Any4D was pretrained on real-world datasets whose motion patterns and scene layouts differ from those in \benchmark{}, its visual tokens become less descriptive on our synthetic scenes.  To bridge the gap, we apply LoRA~\citep{hu2022lora} to the Any4D backbone during training.

\section{Experiments}
\label{experiment}

We design experiments to answer:
(1) Can \method{} predict motions over the entire 3D volume from monocular RGB-D input videos?
(2) How does \method{} perform under novel initial motion conditions, object combinations and background appearance?
(3) Can \method{} perform  (AR) dynamics prediction?
(4) Does \method{} generalize to real-world videos?
(5) Does \method{} support autoregressive multi-view video rendering? For most experiments, we adopt mean displacement error (MDE) and threshold accuracy $\text{Acc}_\delta$ with threshold $\delta=3$ cm as evaluation metrics.  The former measures average L2 distance between the predicted and ground-truth per-point displacements, and the latter calculates the percentage of queried points with MDE lower than the threshold.

\begin{table}[t]
\centering
\caption{%
  \textbf{Comparison with previous method on visible surface points and full volume prediction.}\\
  DELPHI outperforms in full volume while on par with surface points prediction.}
\label{tab:main}
\setlength{\tabcolsep}{4pt}
\begin{tabular}{@{}l| cc cc@{}}
\toprule
& \multicolumn{2}{c}{Visible Surface Points} & \multicolumn{2}{c}{Full Volume} \\
\cmidrule(lr){2-3} \cmidrule(lr){4-5}
Method & MDE (cm) $\downarrow$ & Acc$_\delta$ $\uparrow$ & MDE (cm) $\downarrow$ & Acc$_\delta$ $\uparrow$ \\
\midrule
PGND~\citep{zhang2025pgnd}        & 1.70$\pm$1.26 & 0.90 & 5.57$\pm$1.14 & 0.01 \\
PTv3~\citep{wu2024ptv3}        & 1.77$\pm$1.25 & 0.87 & 4.17$\pm$2.18 & 0.31 \\
Sonata~\citep{wu2025sonata}      & \textbf{1.52$\pm$0.97} & 0.85 & 4.11$\pm$2.16 & 0.32 \\
PointWorld~\citep{huang2026pointworld}  & 1.96$\pm$1.28 & 0.81 & 4.22$\pm$2.20 & 0.30 \\
Any4D~\citep{karhade2025any4d}      & 2.83$\pm$1.69 & 0.71 & 4.39$\pm$2.26  & 0.29 \\
\midrule
\method{} (Ours) & 1.78$\pm$1.01 & 0.88 & \textbf{1.92$\pm$1.20} & \textbf{0.84} \\
\bottomrule
\end{tabular}
\end{table}

\noindent\textbf{Experiment 1: Can \method{} predict motions over the entire 3D volume from monocular RGB-D input videos?}
We study which of point-based, pixel-based and field-based motion representations is best suited to predicting full volumetric motions from partial observations.  We consider 4 point-based methods: PGND, PTv3, Sonata and PointWorld, which operate on point clouds generated from back-projected RGB-D pixels;  we adopt Any4D as the pixel-based approach, taking input as RGB-D videos and outputting 4D motions of observed pixels;  we use PGND as a strong field-based baseline producing a queryable motion field from the input point cloud.  Since all point- and pixel-based methods have tight input-output couplings, we supervise them with motion of visible surface points.  Because they lack the ability to predict amodal motion, we set motion of non-visible points to zero at inference. Both PGND and \method{} are supervised with motions covered the entire 3D volume.

All results are summarized in Table~\ref{tab:main}.  Our method shines at amodal dynamics prediction: while \method{} only achieves competitive performance against strong baselines for visible surface points, it substantially outperforms others for prediction motion over the entire 3D volume, gaining 1.92 cm MDE and 0.84 accuracy compared to 4.11 cm MDE and 0.32 accuracy of the second best method.  Surprisingly, we also observed that the availability of point correspondences makes huge impacts on point-based methods, and we leave an extensive discussion in the Appendix.

\begin{table*}[t]
\centering

\begin{minipage}[t]{0.515\textwidth}
\centering
\caption{\textbf{DELPHI generalizes to novel initial conditions.}
Each row varying one factor relative to the in-domain baseline.}
\label{tab:ood}
\resizebox{\textwidth}{!}{%
\begin{tabular}{l|c}
\toprule
Condition & MDE (cm) $\downarrow$  \\
\midrule
In-domain & $1.92$  \\
Novel initial conditions & $2.04$  \\
Novel object combinations & $2.04$ \\
Novel background appearance & $1.99$ \\
\bottomrule
\end{tabular}
}
\end{minipage}
\hfill
\begin{minipage}[t]{0.455\textwidth}
\centering

\caption{\textbf{DELPHI outperform previous methods in long horizon stability}, @X stands for at step X MDE}
\label{tab:rollout-singleview}
\begin{tabular}{l| ccc}
\toprule
Method & @1 & @5 & @10 \\
\midrule
PGND              & 3.58 & 15.78 & 30.47 \\
PTv3              & 2.83 & 17.15 & 34.83 \\
Sonata          & \textbf{1.67} & \textbf{10.69} & 24.83 \\
PointWorld~ & 2.06 & 13.57 & 24.92 \\
\midrule
\method{} (ours) & 2.23 & 11.30 & \textbf{23.86} \\
\bottomrule
\end{tabular}%

\end{minipage}

\end{table*}

\noindent\textbf{Experiment 2: How does \method{} perform under novel situations?}
To assess the model's robustness to various novel scenarios, we create three held-out test sets, each with unseen initial motion conditions (object positions and velocities), unseen object combinations and unseen background appearances during training.  As shown in Table~\ref{tab:ood}, \method{} demonstrates strong robustness, dropping around $4\%$ of the performance given novel initial conditions and object combinations.  Most remarkably, changes in background appearance have little impact on our method.

\noindent\textbf{Experiment 3: Can \method{} perform autoregressive dynamics prediction?}
To satisfy practical needs for simulation, L4DMs need to predict future dynamics in a long horizon from initial observations.  While only trained to predict next-step motion, we can extend \method{} to an autoregressive dynamics model by alternating dynamics prediction with video rendering.  Concretely, we repeat the process of back-projecting image pixels from the last frame of the input video, transporting them in 3D with predicted motions, then rendering a new RGB-D video frame with updated pixel positions.  This allows \method{} to rollout step by step. For evaluation, we randomly sample $120$ videos from the test set, and predict motion of image pixels from the initial input step by step.  Rolling out predictions 1, 5, and 10 steps forward, we evaluate predicted point motions with MDE. We compare against PGND, PRv3, Sonata and PointWorld, each takes point clouds as input and does not need video rendering.  In this experiment, we set the predicted motion of static background points to zero for all methods.  Results are shown in Table~\ref{tab:rollout-singleview}.  Our method achieves the lowest MDE for predicting point motions at 10 steps in the future ($23.86$ vs. $24.83$ achieved by the second best baseline).

\noindent\textbf{Experiment 4: Does \method{} generalize to real-world videos?}
We study whether simulation data benefits modeling real-world dynamics in two aspects: zero-shot generalization, and dynamics prediction after fine-tuning.  Concretely, we compare three setups: (1) testing \method{} pre-trained in simulation, (2) testing \method{} pre-trained in simulation and fine-tuned on real-world videos, (3) testing \method{} trained only on real-world videos.  We test on Spring-Gaus dataset~\citep{zhong2024springgaus}, that contains RGB videos of 5 deformable objects falling on the desktop, all unseen from \benchmark{} simulation dataset.  We use an off-the-shelf monocular depth estimator~\citep{depth_anything_v2} to label depths on Spring-Gaus.  We adopt a test-time training scheme: training and testing the model on the same set of videos.  Because the dataset lacks ground-truth motion labels, we supervise \method{} with image-rendering loss that optimizes motions of back-projected pixels to reconstruct future video frames, while evaluating models with image-rendering metrics: PSNR, SSIM and LPIPS.  

We autoregressively rollout dynamics predictions 1, 5 and 10 steps forward.  Results are presented in Table~\ref{tab:rollout-prior-ablation}. We make two key observations: (1) \method{} pre-trained on \benchmark{} directly generalizes to real-world videos, matching the trained-from-scratch counterpart, and (2) fine-tuning simulation-trained \method{} outperforms training \method{} from scratch.  Altogether, these results demonstrate that scaling simulation data is promising to tackle real-world dynamics prediction.

\begin{table}[t]
\centering
\caption{\textbf{Prior learned from synthetic data provides AR rollout stability on real-captured data.} \\
We render the surfels displaced by DELPHI and report their photometrics for each rollout step.}
\label{tab:rollout-prior-ablation}

\begin{tabular}{l|ccc|ccc|ccc}
\toprule
& \multicolumn{3}{c|}{PSNR $\uparrow$} & \multicolumn{3}{c|}{SSIM $\uparrow$} & \multicolumn{3}{c}{LPIPS $\downarrow$} \\
\cmidrule(lr){2-4} \cmidrule(lr){5-7} \cmidrule(lr){8-10}   
 & @1 & @5 & @10 & @1 & @5 & @10 & @1 & @5 & @10 \\
\midrule
Zero-shot          & 13.41          & 14.63          & 12.76          & 0.463          & 0.515          & 0.453          & 0.356          & 0.417          & 0.506 \\
LoRA Fine-tune     & 13.42          & \textbf{15.13} & \textbf{14.52} & 0.461          & \textbf{0.529} & \textbf{0.533} & 0.359          & \textbf{0.409} & \textbf{0.460} \\
Train from Scratch & \textbf{13.84} & 12.18          & 12.05          & \textbf{0.490} & 0.361          & 0.359          & \textbf{0.342} & 0.433          & 0.480 \\
\bottomrule
\end{tabular}
\end{table}

\begin{figure}[t]
  \centering
  \includegraphics[width=\linewidth]{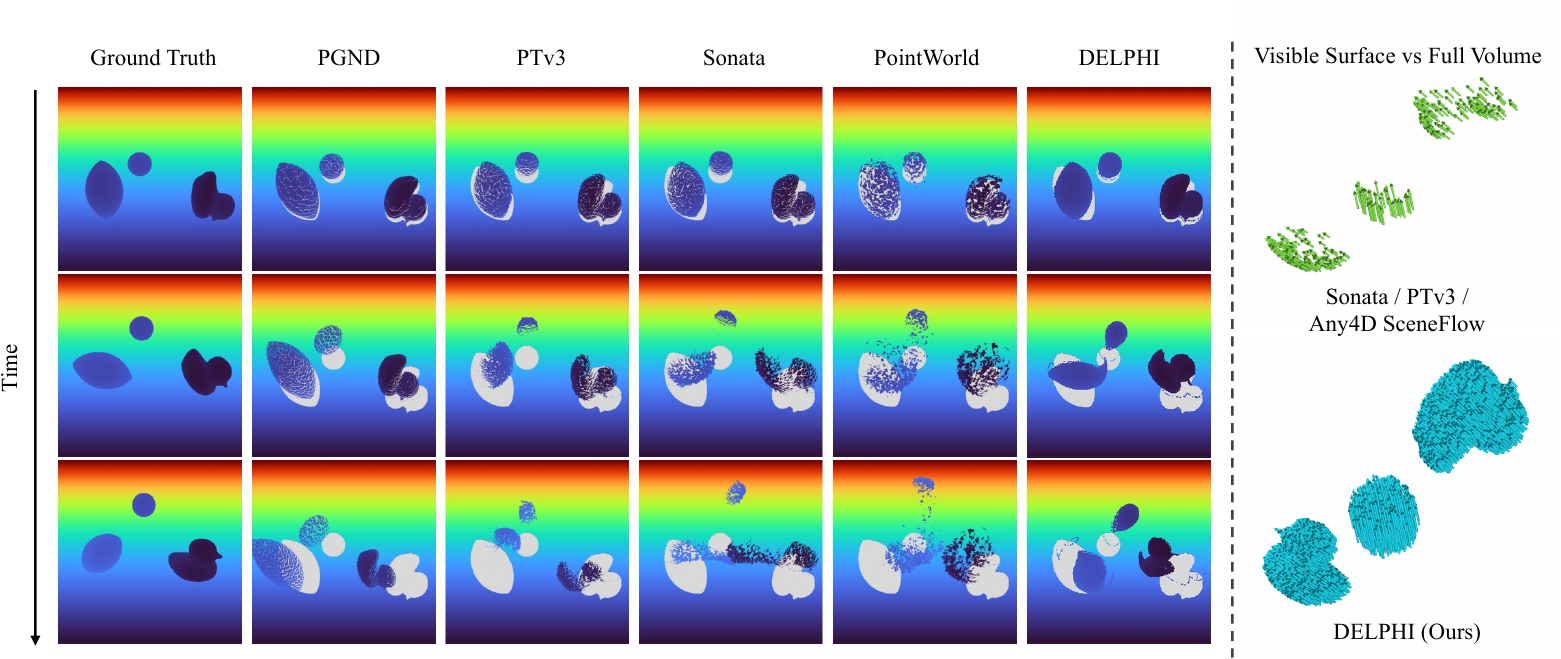}
  \caption{\textbf{Qualitative results compared baselines with our \method{}.} \textbf{Left:} We stack the step at 1,5,10 for each column to show the long horizon results. \method{} is closest to groud-truth depth L1 map even at the most challenging 10-step rollout horizon; \textbf{Right:} Visualized comparison of visible surface point prediction versus full volume prediction.}
  \label{fig:qualitative}
\end{figure}

\noindent\textbf{Experiment 5: Can \method{} support autoregressive multi-view video rendering?}
\method{} outputs a displacement field covering the entire 3D volume, that can be queried with back-projected image pixels from different camera views than the input video, thereby directly supporting multi-view video rendering.  We adopt the same autoregressive dynamics prediction setup as Experiment 3, but additionally render multi-view videos.   We again clarify that our model takes a single-view video as input, while other camera views only provide RGB colors of points in the 3D space.  We present qualitative results in\cref{fig:qualitative}, including single-view rendering in \benchmark{} and Spring-Gaus dataset, and multi-view rendering in \benchmark{}.  We also provide quantitative results in the Appendix that evaluates predicted motions of back-projected pixels from different camera views.

 \begin{figure}[t]
  \centering
  \includegraphics[width=\linewidth]{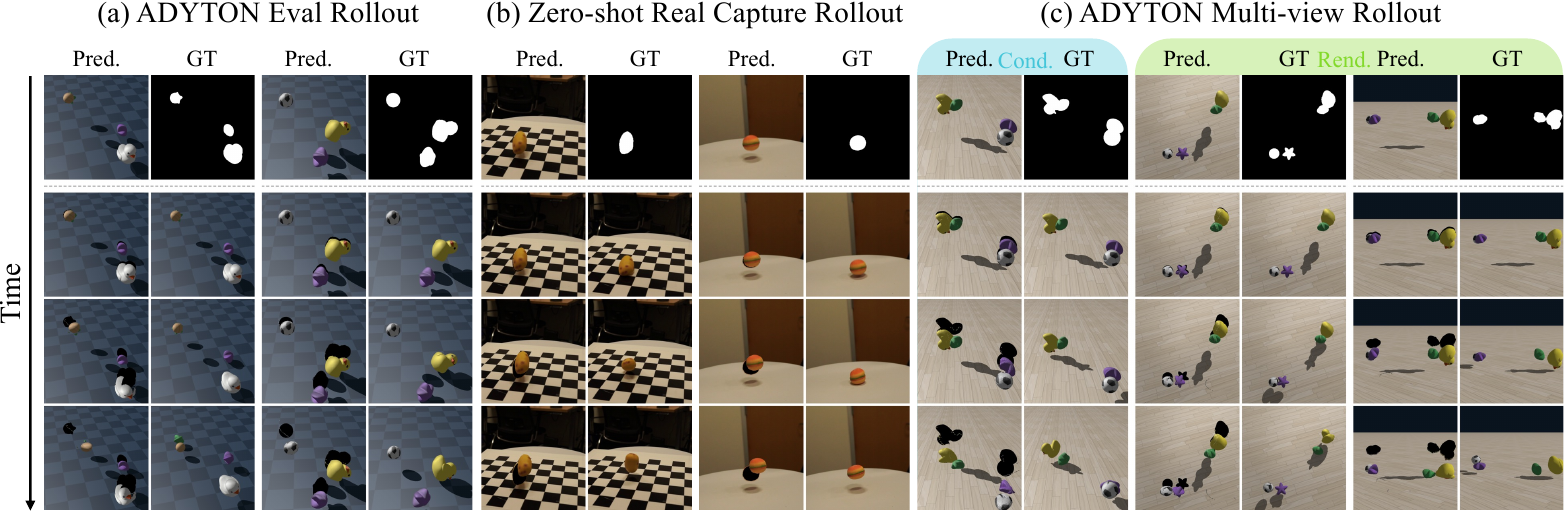}
  \caption{\textbf{Qualitative results of AR rollout experiments.} We pick 4 the most difficult scenes to run zero-shot AR rollout. We stack the step at 1,5,10 for each column to show the long horizon results.}
  \label{fig:qualitative_rollout}
\end{figure}

\noindent\textbf{Ablation Study.}
We analyze the contribution of each model component.  We conduct three ablation experiments on \benchmark{}. Results are summarized in Table~\ref{tab:ablation-combined}.  First, we study the effect of fine-tuning Any4D backbone with LoRA and modulating attentions with spatial biases.  As shown in Table~\ref{tab:ablation}, both components are critical to AR dynamics prediction.  Second, we study the impact of number of input video frames, or termed context length.  As shown in Table~\ref{tab:ablation-context}, longer video contexts help the model to capture dynamics more precisely.  Third, we verify if fusing multi-scale visual tokens benefits dynamics prediction.  As shown in Table~\ref{tab:ablation-scale}, adopting pooled tokens can reduce compute cost albeit negligible performance drop. Here we choose scale 2,4 for balanced FPS and performance.

\begin{table}[t]
\centering
\caption{\textbf{Ablations.} MDE (m, $\downarrow$) with relative change vs.\ the baseline column.
\textbf{(a)} component ablation, single-step and closed-loop rollout. Context length is ablated
separately \textbf{(b)}, since varying it changes the conditioning window and the resulting rollouts are
not step-aligned. \textbf{(c)} Token Scales ablation, single-step regime, relative to the default
context of 7.}
\label{tab:ablation-combined}
\small
\setlength{\tabcolsep}{4pt}
\begin{minipage}[t]{0.48\linewidth}
\centering
\subcaption{Component ablation}
\label{tab:ablation}
\begin{tabular}{l|ccc}
\toprule
 & DELPHI & No LoRA & No spatial bias  \\
\midrule
@1  & 2.6 & 2.2 & 3.3 \\
@5  & 1.4 & 1.5  & 1.7 \\
@10 & 2.9 & 3.2  & 3.2  \\
\bottomrule
\end{tabular}
\end{minipage}%
\hfill
\begin{minipage}[t]{0.25\linewidth}
\centering
\subcaption{Context length ablation}
\label{tab:ablation-context}
\begin{tabular}{lccc}
\toprule
Context & MDE (cm) \\
\midrule
7 & 1.9 \\
4 & 2.0 \\
1 & 3.8 \\
\bottomrule
\end{tabular}
\end{minipage}
\hfill
\begin{minipage}[t]{0.25\linewidth}
\centering
\subcaption{Token scale ablation}
\label{tab:ablation-scale}
\begin{tabular}{lccc}
\toprule
Scale & MDE (cm) & FPS \\
\midrule
1,2,4 & 1.7 & 22.20 \\
2,4 & 1.8 & 26.45 \\
1 & 1.6 & 25.50 \\
\bottomrule
\end{tabular}
\end{minipage}
\end{table}

\noindent\textbf{Visual comparison.}
We visually compare \method{}'s dynamic predictions with those of baselines.  As shown in \cref{fig:qualitative}, each model autoregressively predicts motions of back-projected pixels, and we project these shifted points into monocular depth.  \method{}'s prediction is more accurate while capable of retaining the object's original shape.  As shown in \cref{fig:qualitative}, \method{} predicts point motions across the entire 3D volume, whereas point-based methods (Sonata) handles those of input point clouds and pixel-based methods (Any4D) considers only those of observed image pixels.

\section{Conclusions \& Limitations}
\label{conclusions}

We introduced \benchmark{}, a large-scale simulated benchmark for contact-rich dynamics and \method{}, a vision-conditioned neural flow field that decouples query from observed points to predict full volume dynamics from single-view RGB-D observation. \method{} matches point-tracking baselines on visible surfaces and extends to unobserved regions, suggesting continuous fields as a viable alternative to discrete correspondence.
\textbf{Limitations.} \method{} predicts a single fixed horizon; autoregressive training with consistency objectives could enable longer stable rollout. Imposing explicit physics regularization such as incompressibility or energy conservation might improve real-world adaptability.

\ifpreprint
  \input{8_acknowledgement}
\fi

\bibliographystyle{arxiv_conference}
\bibliography{bibs/main,bibs/twke}

@STRING{NeurIPS = "Advances in Neural Information Processing Systems (NeurIPS)"}

@STRING{ICML = "International Conference on Machine Learning (ICML)"}

@STRING{ICLR = "International Conference on Learning Representations (ICLR)"}

@STRING{CVPR = "Proceedings of the IEEE/CVF Conference on Computer Vision and Pattern Recognition (CVPR)"}

@STRING{ECCV = "Proceedings of the European Conference on Computer Vision (ECCV)"}

@STRING{ICCV = "Proceedings of the IEEE/CVF International Conference on Computer Vision (ICCV)"}

@STRING{CORL = "Conference on Robot Learning (CoRL)"}

@string{JMLR = "Journal of Machine Learning Research (JMLR)"}

@STRING{SIGGRAPH_2016_COURSE = "Association for Computing Machinery's Special Interest Group on Computer Graphics and Interactive Techniques 2016 Courses (ACM SIGGRAPH)"}

@STRING{RSS = "Robotics: Science and Systems (RSS)"}

@article{ha2018world,
  title={World models},
  author={Ha, David and Schmidhuber, J{\"u}rgen},
  journal={arXiv preprint arXiv:1803.10122},
  volume={2},
  number={3},
  pages={440},
  year={2018}
}

@article{lecun2022path,
  title={A path towards autonomous machine intelligence version 0.9. 2, 2022-06-27},
  author={LeCun, Yann},
  journal={Open Review},
  volume={62},
  number={1},
  pages={1--62},
  year={2022}
}

@inproceedings{li2018learning,
  title={Learning particle dynamics for manipulating rigid bodies, deformable objects, and fluids},
  author={Li, Yunzhu and Wu, Jiajun and Tedrake, Russ and Tenenbaum, Joshua B and Torralba, Antonio},
  booktitle=ICLR,
  year={2019},
}

@inproceedings{liu2025geometry,
  title={Geometry-aware 4d video generation for robot manipulation},
  author={Liu, Zeyi and Li, Shuang and Cousineau, Eric and Feng, Siyuan and Burchfiel, Benjamin and Song, Shuran},
  booktitle=ICLR,
  year={2026},
}

@misc{li2026physics,
  title   = {Physics-Based Simulation},
  author  = {Minchen Li and Chenfanfu Jiang and Zhaofeng Luo and Wenxin Du and Chang Yu and {\v{Z}}iga Kova{\v{c}}i{\v{c}} and Tianyi Xie},
  year    = {2026},
  month   = Mar,
  version = {1.0.3},
  url     = {https://phys-sim-book.github.io/}
}

@article{jiang2016material,
  title={The material point method for simulating continuum materials},
  author={Jiang, Chenfanfu and Schroeder, Craig and Teran, Joseph and Stomakhin, Alexey and Selle, Andrew},
  journal=SIGGRAPH_2016_COURSE,
  year={2016}
}

@misc{Genesis,
  author = {Genesis},
  title = {Genesis: A Generative and Universal Physics Engine for Robotics and Beyond},
  month = {December},
  year = {2024},
  url = {https://github.com/Genesis-Embodied-AI/Genesis}
}

@article{kovachki2023neural,
  title={Neural operator: Learning maps between function spaces with applications to pdes},
  author={Kovachki, Nikola and Li, Zongyi and Liu, Burigede and Azizzadenesheli, Kamyar and Bhattacharya, Kaushik and Stuart, Andrew and Anandkumar, Anima},
  journal=JMLR,
  volume={24},
  number={89},
  pages={1--97},
  year={2023}
}

@article{lu2021learning,
  title   = {Learning nonlinear operators via {DeepONet} based on the universal approximation theorem of operators},
  author  = {Lu, Lu and Jin, Pengzhan and Pang, Guofei and Zhang, Zhongqiang and Karniadakis, George Em},
  journal = {Nature Machine Intelligence},
  volume  = {3},
  number  = {3},
  pages   = {218--229},
  year    = {2021}
}

@article{raissi2019physics,
  title={Physics-informed neural networks: A deep learning framework for solving forward and inverse problems involving nonlinear partial differential equations},
  author={Raissi, Maziar and Perdikaris, Paris and Karniadakis, George E},
  journal={Journal of Computational physics},
  volume={378},
  pages={686--707},
  year={2019},
  publisher={Elsevier}
}

@inproceedings{whitney2023learning,
  title={Learning 3d particle-based simulators from rgb-d videos},
  author={Whitney, William F and Lopez-Guevara, Tatiana and Pfaff, Tobias and Rubanova, Yulia and Kipf, Thomas and Stachenfeld, Kimberly and Allen, Kelsey R},
  booktitle=CORL,
  year={2024}
}

@inproceedings{wu2024ptv3,
    title={Point Transformer V3: Simpler, Faster, Stronger},
    author={Wu, Xiaoyang and Jiang, Li and Wang, Peng-Shuai and Liu, Zhijian and Liu, Xihui and Qiao, Yu and Ouyang, Wanli and He, Tong and Zhao, Hengshuang},
    booktitle=CVPR,
    year={2024}
}

@inproceedings{wu2025sonata,
    title={Sonata: Self-Supervised Learning of Reliable Point Representations},
    author={Wu, Xiaoyang and DeTone, Daniel and Frost, Duncan and Shen, Tianwei and Xie, Chris and Yang, Nan and Engel, Jakob and Newcombe, Richard and Zhao, Hengshuang and Straub, Julian},
    booktitle=CVPR,
    year={2025}
}

@inproceedings{wang2024dust3r,
  title={Dust3r: Geometric 3d vision made easy},
  author={Wang, Shuzhe and Leroy, Vincent and Cabon, Yohann and Chidlovskii, Boris and Revaud, Jerome},
  booktitle=CVPR,
  year={2024}
}

@inproceedings{wang2025vggt,
  title={VGGT: Visual Geometry Grounded Transformer},
  author={Wang, Jianyuan and Chen, Minghao and Karaev, Nikita and Vedaldi, Andrea and Rupprecht, Christian and Novotny, David},
  booktitle=CVPR,
  year={2025}
}

@article{karhade2025any4d,
  title={Any4D: Unified Feed-Forward Metric 4D Reconstruction},
  author={Karhade, Jay and Keetha, Nikhil and Zhang, Yuchen and Gupta, Tanisha and Sharma, Akash and Scherer, Sebastian and Ramanan, Deva},
  journal={arXiv preprint arXiv:2512.10935},
  year={2025}
}

@inproceedings{zhang2025d4rt,
  title={Efficiently Reconstructing Dynamic Scenes One D4RT at a Time},
  author={Zhang, Chuhan and Le Moing, Guillaume and others},
  booktitle=CVPR,
  year={2026}
}

@inproceedings{lei2025mosca,
  title={Mosca: Dynamic gaussian fusion from casual videos via 4d motion scaffolds},
  author={Lei, Jiahui and Weng, Yijia and Harley, Adam W and Guibas, Leonidas and Daniilidis, Kostas},
  booktitle=CVPR,
  year={2025}
}

@inproceedings{sajjadi2022srt,
  title={Scene Representation Transformer: Geometry-Free Novel View Synthesis Through Set-Latent Scene Representations},
  author={Sajjadi, Mehdi S M and Meyer, Henning and Pot, Etienne and Bergmann, Urs and Greff, Klaus and Radwan, Noha and Vora, Suhani and Lu{\v{c}}i{\'c}, Mario and Duckworth, Daniel and Dosovitskiy, Alexey and Uszkoreit, Jakob and Funkhouser, Thomas and Tagliasacchi, Andrea},
  booktitle=CVPR,
  year={2022}
}

@inproceedings{li2025freegave,
  title={FreeGave: 3D Physics Learning from Dynamic Videos by Gaussian Velocity},
  author={Li, Jinxi and Song, Ziyang and Zhou, Siyuan and Yang, Bo},
  booktitle=CVPR,
  year={2025}
}

@inproceedings{yu2023hyfluid,
    title={Inferring hybrid neural fluid fields from videos},
    author={Hong-Xing Yu and Yang Zheng and Yuan Gao and Yitong Deng and Bo Zhu and Jiajun Wu},
    booktitle={NeurIPS},
    year={2023}
}

@inproceedings{battaglia2016interactionnets,
  title={Interaction Networks for Learning about Objects, Relations and Physics},
  author={Battaglia, Peter W and Pascanu, Razvan and Lai, Matthew and Rezende, Danilo J and Kavukcuoglu, Koray},
  booktitle=NeurIPS,
  year={2016}
}

@inproceedings{whitney2024vpd,
  title={Learning 3D Particle-Based Simulators from RGB-D Videos},
  author={Whitney, William F and Lopez-Guevara, Tatiana and Pfaff, Tobias and Rubanova, Yulia and Kipf, Thomas and Stachenfeld, Kimberly and Allen, Kelsey R},
  booktitle=ICLR,
  year={2024}
}

@inproceedings{whitney2025hdvpd,
  title={Modeling the Real World with High-Density Visual Particle Dynamics},
  author={Whitney, William F and Varley, Jake and Jain, Deepali and Choromanski, Krzysztof and Singh, Sumeet and Sindhwani, Vikas},
  booktitle=CORL,
  year={2025}
}

@inproceedings{zhang2025pgnd,
  title={Particle-Grid Neural Dynamics for Learning Deformable Object Models from RGB-D Videos},
  author={Zhang, Kaifeng and Li, Baoyu and Hauser, Kris and Li, Yunzhu},
  booktitle=RSS,
  year={2025}
}

@inproceedings{huang2025particleformer,
  title={ParticleFormer: A 3D Point Cloud World Model for Multi-Object, Multi-Material Robotic Manipulation},
  author={Huang, Suning and Chen, Qianzhong and Zhang, Xiaohan and Sun, Jiankai and Schwager, Mac},
  booktitle=CORL,
  year={2025}
}

@inproceedings{sanchez2020learning,
  title={Learning to simulate complex physics with graph networks},
  author={Sanchez-Gonzalez, Alvaro and Godwin, Jonathan and Pfaff, Tobias and Ying, Rex and Leskovec, Jure and Battaglia, Peter},
  booktitle=ICML,
  year={2020}
}

@inproceedings{wu20244d,
  title={4d gaussian splatting for real-time dynamic scene rendering},
  author={Wu, Guanjun and Yi, Taoran and Fang, Jiemin and Xie, Lingxi and Zhang, Xiaopeng and Wei, Wei and Liu, Wenyu and Tian, Qi and Wang, Xinggang},
  booktitle=CVPR,
  year={2024}
}

@inproceedings{kair2024neuralclothsim, 
	title={NeuralClothSim: Neural Deformation Fields Meet the Thin Shell Theory}, 
	author={Navami Kairanda and Marc Habermann and Christian Theobalt and Vladislav Golyanik}, 
	booktitle = NeurIPS, 
	year={2024} 
}

@inproceedings{gaur2026neuralgarsim,
  title     = {NeuralGarSim: Geometry-Agnostic Garment Simulation with Neural Fields},
  author    = {Gaur, Arihant and Kairanda, Navami and Theobalt, Christian and Golyanik, Vladislav},
  booktitle = ECCV,
  year      = {2026}
}

@inproceedings{li2023pacnerfphysicsaugmentedcontinuum,
      title={PAC-NeRF: Physics Augmented Continuum Neural Radiance Fields for Geometry-Agnostic System Identification}, 
      author={Xuan Li and Yi-Ling Qiao and Peter Yichen Chen and Krishna Murthy Jatavallabhula and Ming Lin and Chenfanfu Jiang and Chuang Gan},
      booktitle=ICLR,
      year={2023},
}

@inproceedings{xie2023physgaussian,
      title={PhysGaussian: Physics-Integrated 3D Gaussians for Generative Dynamics}, 
      author={Xie, Tianyi and Zong, Zeshun and Qiu, Yuxing and Li, Xuan and Feng, Yutao and Yang, Yin and Jiang, Chenfanfu},
      booktitle=CVPR,
      year={2024},
}

@article{huang2026pointworld,
  title={PointWorld: Scaling 3D World Models for In-the-Wild Robotic Manipulation},
  author={Huang, Wenlong and others},
  journal={arXiv preprint arXiv:2601.03782},
  year={2026}
}

@inproceedings{sang2025implicitsurfdef,
  title={Implicit Neural Surface Deformation with Explicit Velocity Fields},
  author={Sang, Lu and Canfes, Zehranaz and Cao, Dongliang and Bernard, Florian and Cremers, Daniel},
  booktitle=ICLR,
  year={2025}
}

@inproceedings{liu2026mosiv,
  title={Mosiv: Multi-object system identification from videos},
  author={Liu, Chunjiang and Wang, Xiaoyuan and Lin, Qingran and Xiao, Albert and Chen, Haoyu and Wen, Shizheng and Zhang, Hao and Qi, Lu and Yang, Ming-Hsuan and Jeni, Laszlo A and others},
  booktitle=ICLR,
  year={2026}
}

@inproceedings{tung2023physion++,
  title={Physion++: Evaluating Physical Scene Understanding that Requires Online Inference of Different Physical Properties},
  author={Tung, Hsiao-Yu and Ding, Mingyu and Chen, Zhenfang and Bear, Daniel M. and Gan, Chuang and Tenenbaum, Joshua B. and Yamins, Daniel L. and others},
  booktitle=NeurIPS,
  year={2023}
}

@inproceedings{greff2022kubric,
  title={Kubric: A Scalable Dataset Generator},
  author={Greff, Klaus and Belletti, Francois and Beyer, Lucas and Doersch, Carl and Du, Yilun and Duckworth, Daniel and Fleet, David J. and others},
  booktitle=CVPR,
  pages={3749--3761},
  year={2022}
}

@inproceedings{zheng2023pointodyssey,
  title={PointOdyssey: A Large-Scale Synthetic Dataset for Long-Term Point Tracking},
  author={Zheng, Yang and Harley, Adam W. and Shen, Bokui and Wetzstein, Gordon and Guibas, Leonidas J.},
  booktitle=ICCV,
  year={2023}
}

@inproceedings{zheng2023point,
author = {Yang Zheng and Adam W. Harley and Bokui Shen and Gordon Wetzstein and Leonidas J. Guibas},
title = {PointOdyssey: A Large-Scale Synthetic Dataset for Long-Term Point Tracking},
booktitle = ICCV,
year = {2023}
}

@inproceedings{greff2021kubric,
    title = {Kubric: a scalable dataset generator}, 
    author = {Klaus Greff and Francois Belletti and Lucas Beyer and Carl Doersch and
              Yilun Du and Daniel Duckworth and David J Fleet and Dan Gnanapragasam and
              Florian Golemo and Charles Herrmann and Thomas Kipf and Abhijit Kundu and
              Dmitry Lagun and Issam Laradji and Hsueh-Ti (Derek) Liu and Henning Meyer and
              Yishu Miao and Derek Nowrouzezahrai and Cengiz Oztireli and Etienne Pot and
              Noha Radwan and Daniel Rebain and Sara Sabour and Mehdi S. M. Sajjadi and Matan Sela and
              Vincent Sitzmann and Austin Stone and Deqing Sun and Suhani Vora and Ziyu Wang and
              Tianhao Wu and Kwang Moo Yi and Fangcheng Zhong and Andrea Tagliasacchi},
    booktitle = CVPR,
    year = {2022},
}

@inproceedings{jiang2025phystwin,
  title={Phystwin: Physics-informed reconstruction and simulation of deformable objects from videos},
  author={Jiang, Hanxiao and Hsu, Hao-Yu and Zhang, Kaifeng and Yu, Hsin-Ni and Wang, Shenlong and Li, Yunzhu},
  booktitle=ICCV,
  year={2025}
}

@inproceedings{zhong2024reconstruction,
  title={Reconstruction and simulation of elastic objects with spring-mass 3d gaussians},
  author={Zhong, Licheng and Yu, Hong-Xing and Wu, Jiajun and Li, Yunzhu},
  booktitle=ECCV,
  year={2024},
}

@inproceedings{karaev2025cotracker3,
  title={Cotracker3: Simpler and better point tracking by pseudo-labelling real videos},
  author={Karaev, Nikita and Makarov, Yuri and Wang, Jianyuan and Neverova, Natalia and Vedaldi, Andrea and Rupprecht, Christian},
  booktitle=ICCV,
  year={2025}
}

@inproceedings{vaswani2017attention,
  title={Attention is all you need},
  author={Vaswani, Ashish and Shazeer, Noam and Parmar, Niki and Uszkoreit, Jakob and Jones, Llion and Gomez, Aidan N and Kaiser, {\L}ukasz and Polosukhin, Illia},
  booktitle=NeurIPS,
  year={2017}
}

@inproceedings{niemeyer2019occupancy,
  title={Occupancy flow: 4d reconstruction by learning particle dynamics},
  author={Niemeyer, Michael and Mescheder, Lars and Oechsle, Michael and Geiger, Andreas},
  booktitle=ICCV,
  year={2019}
}

@inproceedings{
si2024difftactile,
title={{DIFFTACTILE}: A Physics-based Differentiable Tactile Simulator for Contact-rich Robotic Manipulation},
author={Zilin Si and Gu Zhang and Qingwei Ben and Branden Romero and Zhou Xian and Chao Liu and Chuang Gan},
booktitle=ICLR,
year={2024},
}

@book{lemaitre1994mechanics,
  title={Mechanics of solid materials},
  author={Lemaitre, Jean and Chaboche, Jean-Louis},
  year={1994},
  publisher={Cambridge university press}
}

@inproceedings{
hu2022lora,
title={Lo{RA}: Low-Rank Adaptation of Large Language Models},
author={Edward J Hu and Yelong Shen and Phillip Wallis and Zeyuan Allen-Zhu and Yuanzhi Li and Shean Wang and Lu Wang and Weizhu Chen},
booktitle=ICLR,
year={2022},
}

@inproceedings{zhong2024springgaus,
    title     = {Reconstruction and Simulation of Elastic Objects with Spring-Mass 3D Gaussians},
    author    = {Zhong, Licheng and Yu, Hong-Xing and Wu, Jiajun and Li, Yunzhu},
    booktitle = ECCV,
    year      = {2024}
}

@inproceedings{tancik2020fourier,
  title={Fourier features let networks learn high frequency functions in low dimensional domains},
  author={Tancik, Matthew and Srinivasan, Pratul and Mildenhall, Ben and Fridovich-Keil, Sara and Raghavan, Nithin and Singhal, Utkarsh and Ramamoorthi, Ravi and Barron, Jonathan and Ng, Ren},
  booktitle=NeurIPS,
  year={2020}
}

@inproceedings{depth_anything_v2,
  title={Depth Anything V2},
  author={Yang, Lihe and Kang, Bingyi and Huang, Zilong and Zhao, Zhen and Xu, Xiaogang and Feng, Jiashi and Zhao, Hengshuang},
  booktitle=NeurIPS,
  year={2024}
}


\newpage
\appendix
\begingroup
\hypersetup{colorlinks=false, linkcolor=black}
\hypersetup{pdfborder={0 0 0}}

\section*{Appendix}
\etocdepthtag.toc{mtappendix}
\etocsettagdepth{mtchapter}{none}
\etocsettagdepth{mtappendix}{subsection}
\etocsettocstyle{}{}
\tableofcontents
\endgroup


\lstset{
  basicstyle=\ttfamily\small,
  backgroundcolor=\color{gray!10},
  frame=single,
  breaklines=true,
  xleftmargin=0pt,      
  framexleftmargin=0pt,  
  captionpos=b,
  aboveskip=1em,
  belowskip=1em,
}

\section{Extended Discussions on Related Work}
\label{app:related_work}

\begin{table}[!h]
\centering
\caption{\textbf{ADYTON benchmark summary.} The elastic group comprises 5 mesh geometries with 2 stiffness/density variants each (10 objects). The elastoplastic group comprises 4 mesh geometries with 2 yield-stress variants each (8 objects). Within each group, variants share identical geometry and differ only in constitutive parameters. Deformation sub-patterns reuse motion profiles from the Free/Gravity and Contact/Collision families respectively. We refer to Appendix~\ref{app:object_pool} for more details.}
\label{tab:benchmark_detail}
\begin{minipage}[c]{0.66\linewidth}
\centering
\renewcommand{\arraystretch}{0.92}
\resizebox{\textwidth}{!}{
\begin{tabular}[t]{@{}lll@{}}
\toprule
Family & Pattern & Material \\
\midrule
Free/Gravity & free fall & Elastic \\
& projectile & Elastic \\
& spin dominant & Elastic \\
\midrule
Collision & two-object collision & Elastic \\
& glancing & Elastic \\
& multi-object collision & Elastic \\
\midrule
\multirow{4}{*}{Deformation}
& temporal deformation (collision) & ElastoPlastic \\
& temporal deformation (fall) & ElastoPlastic \\
& persistent deformation (collision) & ElastoPlastic \\
& persistent deformation (fall) & ElastoPlastic \\
\bottomrule
\end{tabular}
}
\end{minipage}
\hfill
\begin{minipage}[c]{0.31\linewidth}
\centering
\renewcommand{\arraystretch}{0.86}
\tb{@{}cc@{}}{0.02}{
    \imw{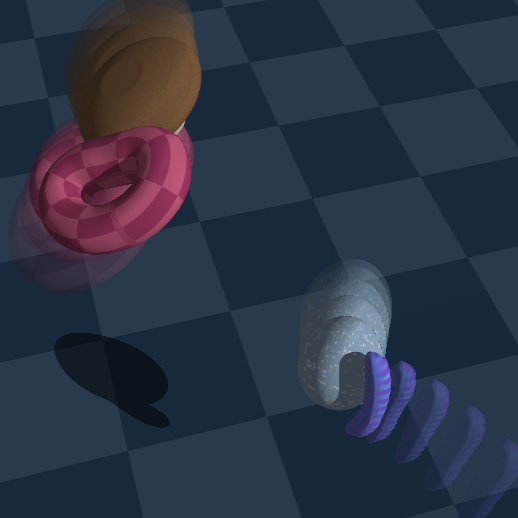}{0.46} & \imw{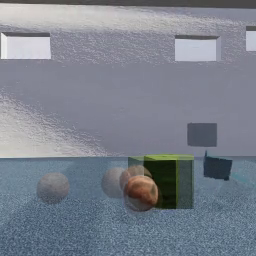}{0.46} \\
    {\small \benchmark{}} & {\small Physion++} \\
    \imw{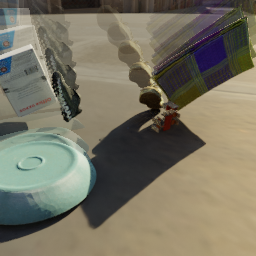}{0.46} & \imw{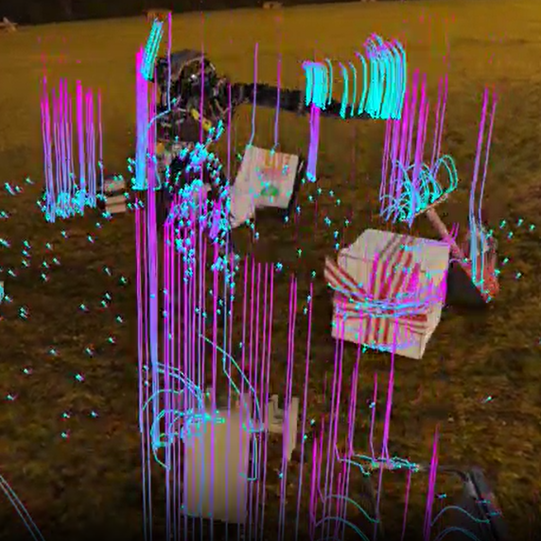}{0.46} \\
    {\small Kubric} & {\small PointOdyssey}
}
\end{minipage}
\vspace{-2mm}
\end{table}

\subsection{Benchmark Comparison}

Several synthetic benchmarks have been proposed for evaluating physical scene understanding, yet none adequately addresses the challenge of dense motion prediction for deformable materials. Physion++ \cite{tung2023physion++} primarily focuses on rigid-body interactions with only a limited number of textile examples, and its evaluation protocol is designed around visual question answering rather than dense, per-point motion forecasting. Kubric \cite{greff2022kubric} offers massive scale and object diversity, but restricts its scope entirely to rigid-body dynamics, precluding evaluation on soft or deformable materials. PointOdyssey \cite{zheng2023pointodyssey} provides large-scale synthetic sequences with long-range point tracking; however, it covers only rigid and articulated objects and lacks clean per-object motion attribution, making it difficult to disentangle object-level contributions to the observed motion field. In contrast, our benchmark is specifically designed to evaluate dense displacement prediction over a broad range of material behaviors—including elastic, plastic, and granular deformation—with explicit per-point object and material annotations, thereby enabling systematic assessment of models that aim to capture the full spectrum of everyday physical interactions.


\section{Benchmark Generation Pipeline}
\label{app:benchmark_pipeline}

This appendix documents the complete design of the
\textsc{ADYTON} benchmark generation pipeline,
covering the dataset split (\cref{app:dataset_split}),
object pool (\cref{app:object_pool}),
simulation logic (\cref{app:sim_pipeline}),
and criticality scoring (\cref{app:criticality}).

\subsection{Dataset Split}
\label{app:dataset_split}

The 12,200 scenes are divided into three splits: Train (10,000),
Eval (2,000), and Floor~Eval (200).
The Eval split holds out novel object combinations by drawing
co-occurring objects from buckets disjoint from those seen in training;
test scenes may also contain repeated geometry instances, which are
excluded from training scenes.
The Floor~Eval split additionally introduces photorealistic floor
textures unseen during training, evaluating OOD generalization along
the scene-layout axis.
Per-pattern sample counts are listed in \cref{tab:dataset_split}.

\begin{table}[H]
\centering
\caption{Dataset split statistics. EP = ElastoPlastic.
         Floor Eval inherits the same per-pattern breakdown as Eval
         at $\frac{1}{10}$ scale.}
\label{tab:dataset_split}
\small
\setlength{\tabcolsep}{4pt}
\begin{tabular}{@{}llrrrll@{}}
\toprule
Split & Family & Pattern & Samples & Objects & Material & OOD axes \\
\midrule
\multirow{8}{*}{Train}
 & \multirow{3}{*}{Free/Gravity}    & free\_fall    & 1,000 & 3 elastic & Elastic       & --- \\
 &                                   & projectile    & 1,000 & 3 elastic & Elastic       & --- \\
 &                                   & spin\_dominant& 1,000 & 3 elastic & Elastic       & --- \\
\cmidrule{2-7}
 & \multirow{3}{*}{Contact/Collision}& direct\_hit   & 1,000 & 3 elastic & Elastic       & --- \\
 &                                   & glancing      & 1,000 & 3 elastic & Elastic       & --- \\
 &                                   & simultaneous  & 1,000 & 4--5 elastic & Elastic    & --- \\
\cmidrule{2-7}
 & \multirow{2}{*}{Deformation}      & recovery      & 2,000 & 3--4 EP   & ElastoPlastic & --- \\
 &                                   & persistent    & 2,000 & 3--4 EP   & ElastoPlastic & --- \\
\cmidrule{1-7}
\multicolumn{3}{@{}l}{\textit{Train total}} & 10,000 \\
\midrule
\multirow{8}{*}{Eval}
 & \multirow{3}{*}{Free/Gravity}    & free\_fall    & 200 & 3 elastic & Elastic       & Object combo \\
 &                                   & projectile    & 200 & 3 elastic & Elastic       & Object combo \\
 &                                   & spin\_dominant& 200 & 3 elastic & Elastic       & Object combo \\
\cmidrule{2-7}
 & \multirow{3}{*}{Contact/Collision}& direct\_hit   & 200 & 3 elastic & Elastic       & Object combo \\
 &                                   & glancing      & 200 & 3 elastic & Elastic       & Object combo \\
 &                                   & simultaneous  & 200 & 4--5 elastic & Elastic    & Object combo \\
\cmidrule{2-7}
 & \multirow{2}{*}{Deformation}      & recovery      & 400 & 3--4 EP   & ElastoPlastic & Object combo \\
 &                                   & persistent    & 400 & 3--4 EP   & ElastoPlastic & Object combo \\
\cmidrule{1-7}
\multicolumn{3}{@{}l}{\textit{Eval total}} & 2,000 \\
\midrule
\multirow{8}{*}{Floor Eval}
 & \multirow{3}{*}{Free/Gravity}    & free\_fall    & 20 & 3 elastic & Elastic       & Object combo + Floor \\
 &                                   & projectile    & 20 & 3 elastic & Elastic       & Object combo + Floor \\
 &                                   & spin\_dominant& 20 & 3 elastic & Elastic       & Object combo + Floor \\
\cmidrule{2-7}
 & \multirow{3}{*}{Contact/Collision}& direct\_hit   & 20 & 3 elastic & Elastic       & Object combo + Floor \\
 &                                   & glancing      & 20 & 3 elastic & Elastic       & Object combo + Floor \\
 &                                   & simultaneous  & 20 & 4--5 elastic & Elastic    & Object combo + Floor \\
\cmidrule{2-7}
 & \multirow{2}{*}{Deformation}      & recovery      & 40 & 3--4 EP   & ElastoPlastic & Object combo + Floor \\
 &                                   & persistent    & 40 & 3--4 EP   & ElastoPlastic & Object combo + Floor \\
\cmidrule{1-7}
\multicolumn{3}{@{}l}{\textit{Floor Eval total}} & 200 \\
\midrule
\multicolumn{3}{@{}l}{\textbf{Total}} & \textbf{12,200} \\
\bottomrule
\end{tabular}
\end{table}

\subsection{Object Pool Configuration}
\label{app:object_pool}

The object pool contains 18 objects organized in three levels:
\textbf{group} $\to$ \textbf{geometry} $\to$ \textbf{variant}.
The \emph{elastic} group (5 geometries $\times$ 2 variants = 10 objects)
is used by Free/Gravity and Contact/Collision families;
the \emph{elastoplastic} group (4 geometries $\times$ 2 variants = 8 objects)
is used by the Deformation family.

\paragraph{Elastic group.}
Each geometry has an A variant (stiffer, heavier) and a B variant (softer, lighter),
both sharing the same mesh but differing in texture.
The Young's modulus $E$ and density $\rho$ are intentionally different between
variants to represent distinct real-world materials
(e.g., a hard leather football vs.\ a softer recreational ball).

\begin{table}[H]
\centering
\caption{Elastic object material parameters.}
\label{tab:elastic_params}
\small
\begin{tabular}{@{}llrrr@{}}
\toprule
Label & geometry & $E$ (Pa) & $\nu$ & $\rho$ (kg/m$^3$) \\
\midrule
duck\_A       & duck         & $5\times10^5$ & 0.35 & 800  \\
duck\_B       & duck         & $2\times10^5$ & 0.35 & 600  \\
sphere\_A     & sphere       & $8\times10^6$ & 0.28 & 700  \\
sphere\_B     & sphere       & $1\times10^5$ & 0.32 & 400  \\
football\_A   & football     & $2\times10^6$ & 0.35 & 850  \\
football\_B   & football     & $5\times10^5$ & 0.38 & 630  \\
rubber\_star\_A & rubber\_star & $2\times10^5$ & 0.45 & 500  \\
rubber\_star\_B & rubber\_star & $3\times10^4$ & 0.46 & 400  \\
soap\_A       & soap         & $5\times10^6$ & 0.30 & 1100 \\
soap\_B       & soap         & $1\times10^6$ & 0.38 & 750  \\
\bottomrule
\end{tabular}
\end{table}

\paragraph{Elastoplastic group.}
Each geometry has a \emph{recovery} variant (high von Mises yield stress,
deforms then returns toward the original shape) and a \emph{persistent} variant
(low yield stress, retains the deformed shape).
For each geometry, the recovery variant uses a higher von Mises yield stress than
the persistent variant, biasing the material response toward elastic recovery
rather than permanent plastic deformation. The exact recovery-to-persistent
yield-stress ratio is object-dependent and follows the values specified in the
object configuration. The Young's modulus $E$ also differs across variants,
reflecting distinct physical material presets rather than a single-parameter
scaling.

\begin{table}[H]
\centering
\caption{Elastoplastic object material parameters.}
\label{tab:ep_params}
\small
\begin{tabular}{@{}llrrrr@{}}
\toprule
Label & geometry & $E$ (Pa) & $\nu$ & $\rho$ (kg/m$^3$) & $\sigma_y$ (Pa) \\
\midrule
egg\_recovery        & egg      & $2\times10^5$ & 0.35 & 800  & 80\,000 \\
egg\_persistent      & egg      & $5\times10^5$ & 0.38 & 800  & 30\,000 \\
mushroom\_recovery   & mushroom & $1\times10^5$ & 0.38 & 1200 & 50\,000 \\
mushroom\_persistent & mushroom & $3\times10^5$ & 0.40 & 1200 & 25\,000 \\
torus\_recovery      & torus    & $5\times10^4$ & 0.43 & 450  & 25\,000 \\
torus\_persistent    & torus    & $8\times10^4$ & 0.45 & 450  & 7\,000  \\
worm\_recovery       & worm     & $3\times10^4$ & 0.45 & 200  & 12\,000 \\
worm\_persistent     & worm     & $6\times10^4$ & 0.48 & 200  & 4\,000  \\
\bottomrule
\end{tabular}
\end{table}

\paragraph{Object selection in the generator.}
During generation, object sampling is controlled by the execution mode.
In \texttt{train} mode, the generator first samples unique geometries without
replacement and then samples one variant from each selected geometry. Therefore,
two objects sharing the same mesh geometry cannot appear in the same training
scene. In \texttt{eval} mode, objects are sampled with replacement from the
eligible pool, so repeated geometries and even repeated variants are allowed.
For deformation scenes, an additional \texttt{variant\_filter} is applied:
a \texttt{recovery} scene only samples recovery variants, and a
\texttt{persistent} scene only samples persistent variants. This filter is
applied in both train and eval modes, so OOD object-combination evaluation
does not mix recovery and persistent materials within one deformation scene.

\subsection{Simulation Pipeline Details}
\label{app:sim_pipeline}

Each sample follows a fixed execution sequence:
object placement, kick / initial velocity application, camera positioning,
and recorded simulation with rendering.
All scenes are simulated for 450 recorded steps with timestep
$\Delta t = 0.003125$\,s and 25 internal solver substeps per step,
corresponding to approximately $1.41$\,s of simulated physical time.
The rendered preview is saved at 30\,fps, yielding an approximately
15\,s video.
The scenario family determines the entire execution path---which functions
are called, which parameter ranges are used, and how the camera is placed.

\subsubsection{Object Placement}
\label{app:placement}

Objects are placed sequentially using a rejection-sampling loop.
For each object, up to 500 candidate positions are sampled uniformly
within scenario-specific bounds.
A candidate is accepted only if its center-to-center distance to every
previously placed object satisfies
\begin{equation}
  d(i,j) \;\ge\; r_i + r_j + \delta,
  \label{eq:placement_sep}
\end{equation}
where $r_i, r_j$ are bounding-sphere radii and $\delta = 0.35$\,m is
the minimum surface gap.
Bounding-sphere radii are estimated from mesh vertices
(maximum distance from centroid to any vertex, scaled by the morph
scale factor) for mesh objects, or from analytic formulas for primitives.
Each object also receives a uniformly random yaw rotation.

\paragraph{Placement bounds.}
The spatial sampling region is adjusted per scenario
to match the physical requirements of each motion type
(\cref{tab:placement_bounds}).
Contact/Collision scenes place objects higher to provide sufficient
flight distance before collision.
Deformation/impact\_induced uses a lower range than elastic contact
because elastoplastic objects are softer and require less separation.
Simultaneous scenes widen the XY bounds to accommodate multiple
non-interfering collision pairs.

\begin{table}[H]
\centering
\caption{Per-scenario placement bounds.}
\label{tab:placement_bounds}
\small
\begin{tabular}{@{}lcc@{}}
\toprule
Scenario & XY bounds (m) & Z range (m) \\
\midrule
Free/Gravity (all patterns)       & $[-0.8,\;0.8]^2$ & $[0.50,\;0.90]$ \\
Contact/Collision (elastic)       & $[-0.8,\;0.8]^2$ & $[0.90,\;1.20]$ \\
Deformation / ground\_compression & $[-0.8,\;0.8]^2$ & $[0.50,\;0.90]$ \\
Deformation / impact\_induced     & $[-0.8,\;0.8]^2$ & $[0.70,\;1.00]$ \\
Simultaneous (any family)         & $[-1.5,\;1.5]^2$ & same as family \\
\bottomrule
\end{tabular}
\end{table}

\begin{figure}[!t]
\centering
\includegraphics[page=1,width=0.95\linewidth, keepaspectratio]{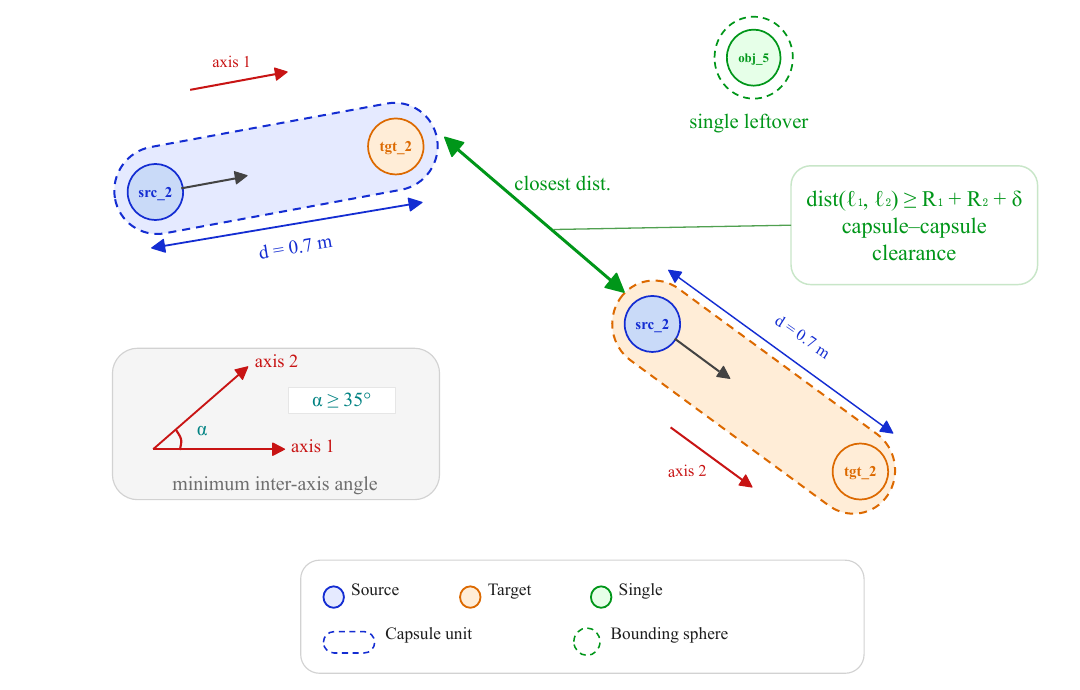}
\caption{%
    \textbf{Capsule-based placement for simultaneous collisions}
    (top-down schematic, not drawn to scale).
    Each source--target pair is treated as a capsule whose segment connects
    the two object centers and whose radius is the larger member radius.
    The pair distance is fixed to $0.7$\,m, while different pair axes are
    constrained to be separated by at least $35^\circ$ when possible.
    Capsule--capsule and capsule--sphere clearance tests prevent different
    collision corridors from overlapping.
}
\label{fig:capsule_placement}
\end{figure}

\paragraph{Structured placement for simultaneous collisions.}
The \texttt{simultaneous} pattern requires arranging two disjoint collision
pairs whose approach corridors do not interfere.
This uses a capsule-based placement strategy (\cref{fig:capsule_placement}):
\begin{enumerate}
\item Randomly partition the picked objects into two (source, target) pairs
      plus any remaining singles.
\item For each pair, sample a random approach axis in the XY plane.
      If multiple pairs exist, the axis selection is retried (up to 128
      attempts) to enforce a minimum inter-pair angle of $35^\circ$,
      ensuring that the two collision corridors are sufficiently separated.
\item Fix each pair's initial center-to-center distance to $0.7$\,m along
      its approach axis.
\item Model each pair as a capsule-shaped placement unit---a line segment
      connecting the two object centers, with radius equal to the larger
      bounding-sphere radius of the two members.
\item Place capsule units and any remaining single objects using
      capsule-capsule and capsule-sphere minimum-distance checks.
      The capsule-capsule distance is computed via the standard
      closest-point-on-two-segments algorithm.
\item Expand capsule units back into individual object positions.
\end{enumerate}
The same (source, target) pair assignments produced during placement are
reused for the kick phase, guaranteeing geometric consistency between
initial positions and velocity directions.

\subsubsection{Kick / Initial Velocity}
\label{app:kick}

Kicks are applied at frame~1 of the simulation.
Frame~0 is an initial solver step that allows Genesis to settle internal state
(e.g., particle-grid mapping).
Two kick functions are used, selected by the scenario family.

\paragraph{Clearance-guided safe kick (Free/Gravity).}
This function assigns an initial velocity while avoiding object-object
contacts, preserving the no-contact semantics of the Free/Gravity family.
Despite the function name in code, the selected horizontal direction is not
purely ``away'' from the scene: candidate directions are scored by collision
clearance, with a small additional bias toward the scene center to keep
objects in view.
\begin{enumerate}
\item Sample 96 candidate directions uniformly in the XY plane
      (with a random angular offset for per-sample variation).
\item For each candidate direction, compute the minimum lateral clearance
      to every other object's bounding sphere along the travel path up to
      a horizon distance of $\max(1.6,\; 2.2 \times R_{\text{scene,xy}})$.
      A direction is rejected if any clearance is negative.
      A small score bonus of $+0.2$ is added for directions pointing
      toward the scene center, biasing kicked objects to stay in frame.
\item Select the direction with the highest clearance score among candidates
      that are both collision-free and not pointing away from the scene center.
      If no such horizontal direction exists, the implementation falls back
      to a vertical-only kick by setting the horizontal speed to zero.
\item Compose the velocity from two independent components:
      horizontal speed sampled from the pattern's speed range and
      vertical speed sampled from a separate z-speed range (always upward).
      When spin is enabled,
      angular velocity $\bm{\omega}$ is sampled as
      $\mathcal{N}(\mathbf{0}, \sigma_{\text{spin}}^2 \mathbf{I})$, and
      per-particle velocity is $\mathbf{V} = \mathbf{v}_{\text{lin}}
      + \bm{\omega} \times (\mathbf{x} - \bar{\mathbf{x}})$.
\end{enumerate}

\paragraph{Kick toward target (Contact/Collision).}
This function kicks source objects toward target objects to produce
intentional collisions.
For each collision pair:
\begin{enumerate}
\item \textit{Pair selection with validity scoring.}
      When pairs are not pre-assigned (non-simultaneous patterns),
      candidate (source, target, desired\_distance) triples are evaluated
      with a three-level score:
      0 = clear path and no post-repositioning overlap,
      1 = approach corridor partially blocked by a third object,
      2 = overlap with another object after repositioning.
      The triple with the lowest score is selected.
      For simultaneous patterns, pairs are pre-assigned during
      the capsule-based placement phase.
\item \textit{Repositioning.}
      If a target distance range is specified,
      the source object's particles are rigidly translated along
      the approach line so that the center-to-center distance equals
      the sampled desired distance before the kick.
      The position-shift vector is recorded for later replay.
\item \textit{Velocity assignment.}
      A speed is sampled uniformly from the pattern's speed range
      and applied in the direction from source center to target center,
      plus optional spin.
\end{enumerate}

\begin{figure}[!t]
\centering
\includegraphics[page=2,width=0.95\linewidth, keepaspectratio]{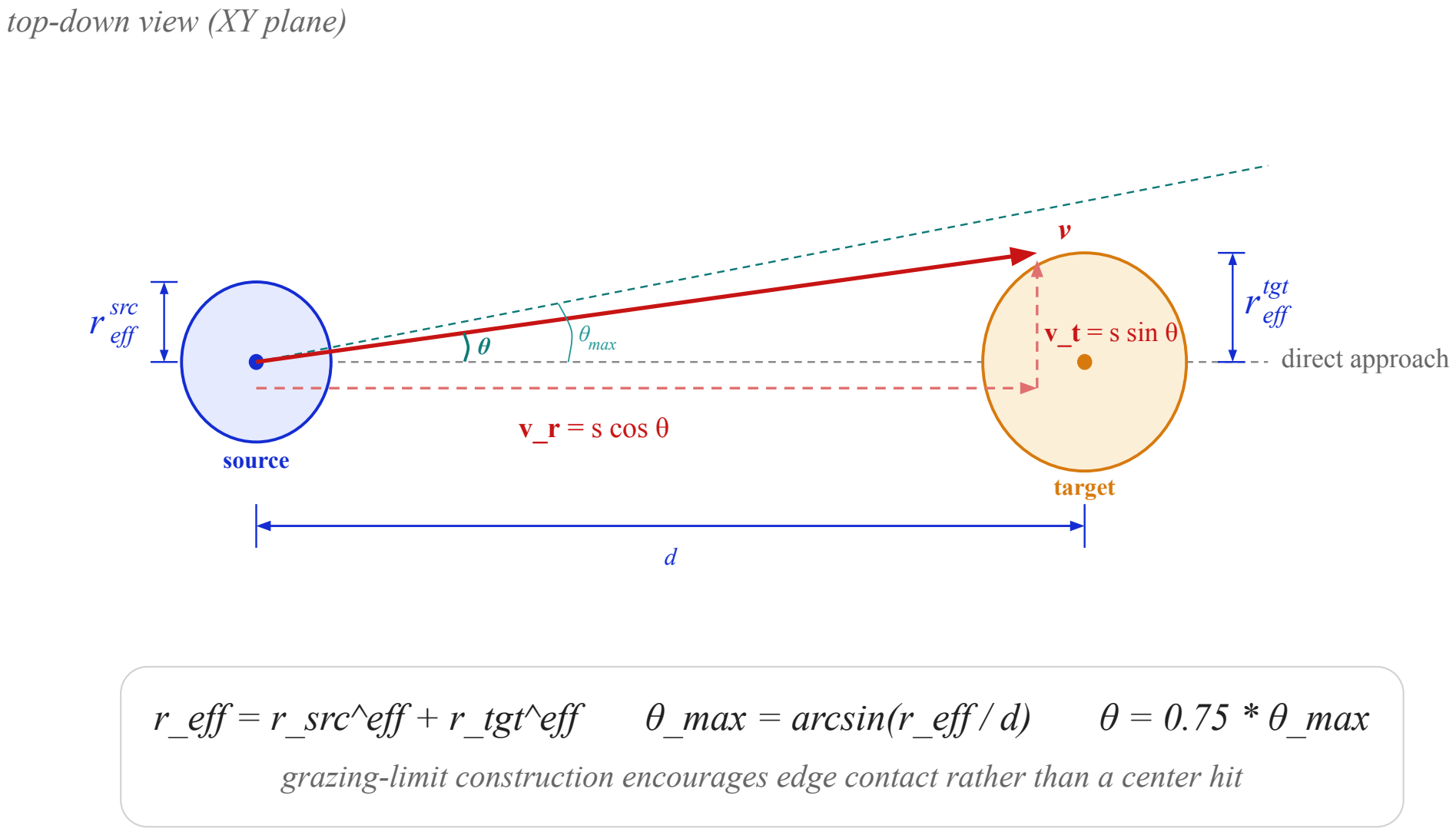}
\caption{%
    \textbf{Glancing deflection geometry} (top-down schematic).
    The direct source-to-target direction defines the radial axis, and the
    generator selects one of the two tangential sides based on the larger
    combined effective extent of the source and target. The sampled speed
    $s$ is decomposed into radial and tangential components using
    $\theta=0.75\,\theta_{\max}$, yielding controlled edge contact rather
    than a head-on collision.
}
\label{fig:glancing_geometry}
\end{figure}

\paragraph{Glancing deflection.}
For the \texttt{glancing} pattern, the velocity direction is deflected
away from the target center to produce edge-to-edge contact
(\cref{fig:glancing_geometry}):
\begin{enumerate}
\item Compute the tangential direction perpendicular to the approach line
      in the XY plane.
\item Evaluate both tangential sides.
      For each side, compute the effective radius by projecting source and
      target particles onto the tangential direction and summing the
      maximum extents.
      Select the side with the largest combined effective radius,
      ensuring robust contact even with non-spherical objects.
\item Let $r_{\mathrm{eff}}$ be the combined effective tangential extent of
      the source and target on the selected side.
      Compute
      $\theta_{\max} = \arcsin\!\bigl(r_{\mathrm{eff}} / d\bigr)$,
      the critical angle at which the deflected trajectory just grazes the
      combined extent.
      Set $\theta = 0.75\,\theta_{\max}$ to bias the trajectory toward
      robust edge contact while avoiding a near-miss trajectory.
\item Decompose the total speed into
      radial $v_r = s\cos\theta$ (toward target)
      and tangential $v_t = s\sin\theta$ (side-slip).
      The final velocity is
      $\mathbf{v} = v_r\,\hat{\mathbf{r}} + v_t\,\hat{\mathbf{t}}$
      where $\hat{\mathbf{r}}$ and $\hat{\mathbf{t}}$ are the radial
      and chosen tangential unit vectors.
\end{enumerate}

\paragraph{Kick replay for two-pass camera.}
In contact/collision scenes, the kick is first applied during a
non-rendered preview pass (see \cref{app:camera}).
The full kick state---linear velocity vector, angular velocity,
position shift, and pair assignment---is recorded.
During the subsequent recorded pass, these parameters are replayed
verbatim via a dedicated replay function with no resampling,
guaranteeing that the rendered rollout is identical to the previewed one.

\paragraph{Per-pattern parameter tables.}
\Cref{tab:fg_kick,tab:cc_kick,tab:deform_kick} list the complete
parameter ranges for each pattern.

\begin{table}[H]
\centering
\caption{Free/Gravity kick parameters.}
\label{tab:fg_kick}
\small
\begin{tabular}{@{}lcccc@{}}
\toprule
Pattern & Horiz.\ speed (m/s) & Vert.\ speed (m/s) & Spin scale & Num kicks \\
\midrule
free\_fall      & --- & --- & ---  & 0 \\
projectile     & 0.5--1.0 & 0.8--1.5 & ---  & 1 \\
spin\_dominant  & 0.3--0.6 & 0.8--1.2 & 10.0 & 1 \\
\bottomrule
\end{tabular}
\end{table}

\begin{table}[H]
\centering
\caption{Contact/Collision kick parameters (elastic objects).}
\label{tab:cc_kick}
\small
\begin{tabular}{@{}lccccc@{}}
\toprule
Pattern & Speed (m/s) & Glancing & Num kicks & Objects & Target dist (m) \\
\midrule
direct\_hit    & 1.5--1.8 & No  & 1 & 3   & 0.7--1.0 \\
glancing      & 1.9--2.2 & Yes & 1 & 3   & 0.7--1.0 \\
simultaneous  & 1.5--1.8 & No  & 2 & 4--5 & 0.7 \\
\bottomrule
\end{tabular}
\end{table}

\begin{table}[H]
\centering
\caption{Deformation / impact\_induced kick speeds (elastoplastic objects).
         Persistent variants use higher speeds to compensate for greater
         energy absorption at low yield stress.}
\label{tab:deform_kick}
\small
\begin{tabular}{@{}lcc@{}}
\toprule
Sub-pattern & Recovery speed (m/s) & Persistent speed (m/s) \\
\midrule
direct\_hit    & 1.8--2.1 & 2.5--2.8 \\
glancing      & 2.2--2.5 & 2.9--3.2 \\
simultaneous  & 1.8--2.1 & 2.5--2.8 \\
\bottomrule
\end{tabular}
\end{table}

\subsubsection{Camera Logic}
\label{app:camera}

\begin{figure}[!t]
\centering
\includegraphics[page=3,width=0.95\linewidth, keepaspectratio]{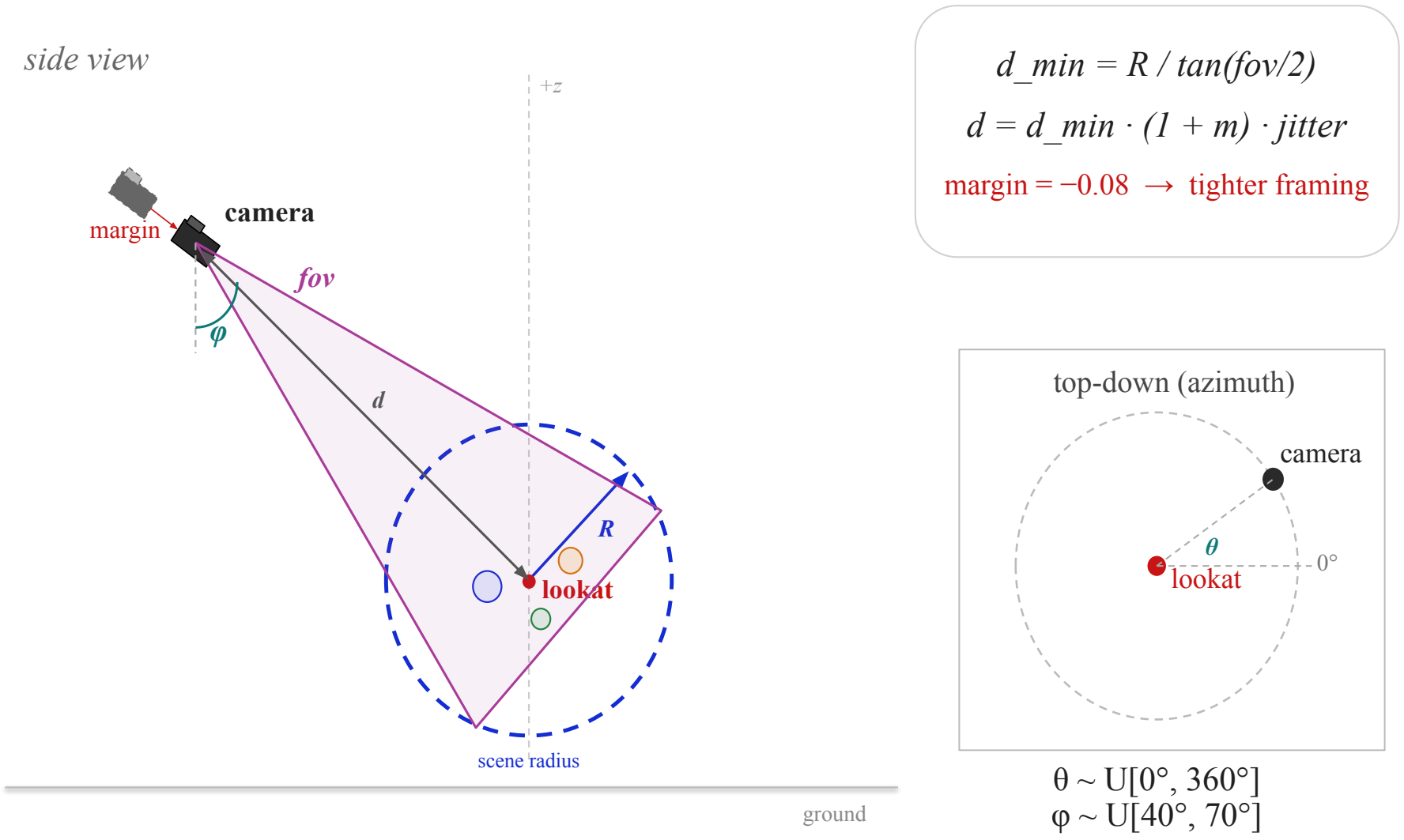}
\caption{%
    \textbf{Generic camera placement geometry}.
    Given a lookat point and scene radius $R$, the camera is sampled on a
    spherical shell with azimuth $\theta\sim\mathcal{U}(0^\circ,360^\circ)$
    and elevation $\varphi\sim\mathcal{U}(40^\circ,70^\circ)$.
    The distance follows
    $d = \frac{R}{\tan(\mathrm{fov}/2)}(1+m)j$.
    A negative margin produces intentionally tighter framing.
}
\label{fig:camera_geometry}
\end{figure}

\begin{figure}[!t]
\centering
\includegraphics[page=4,width=0.95\linewidth, keepaspectratio]{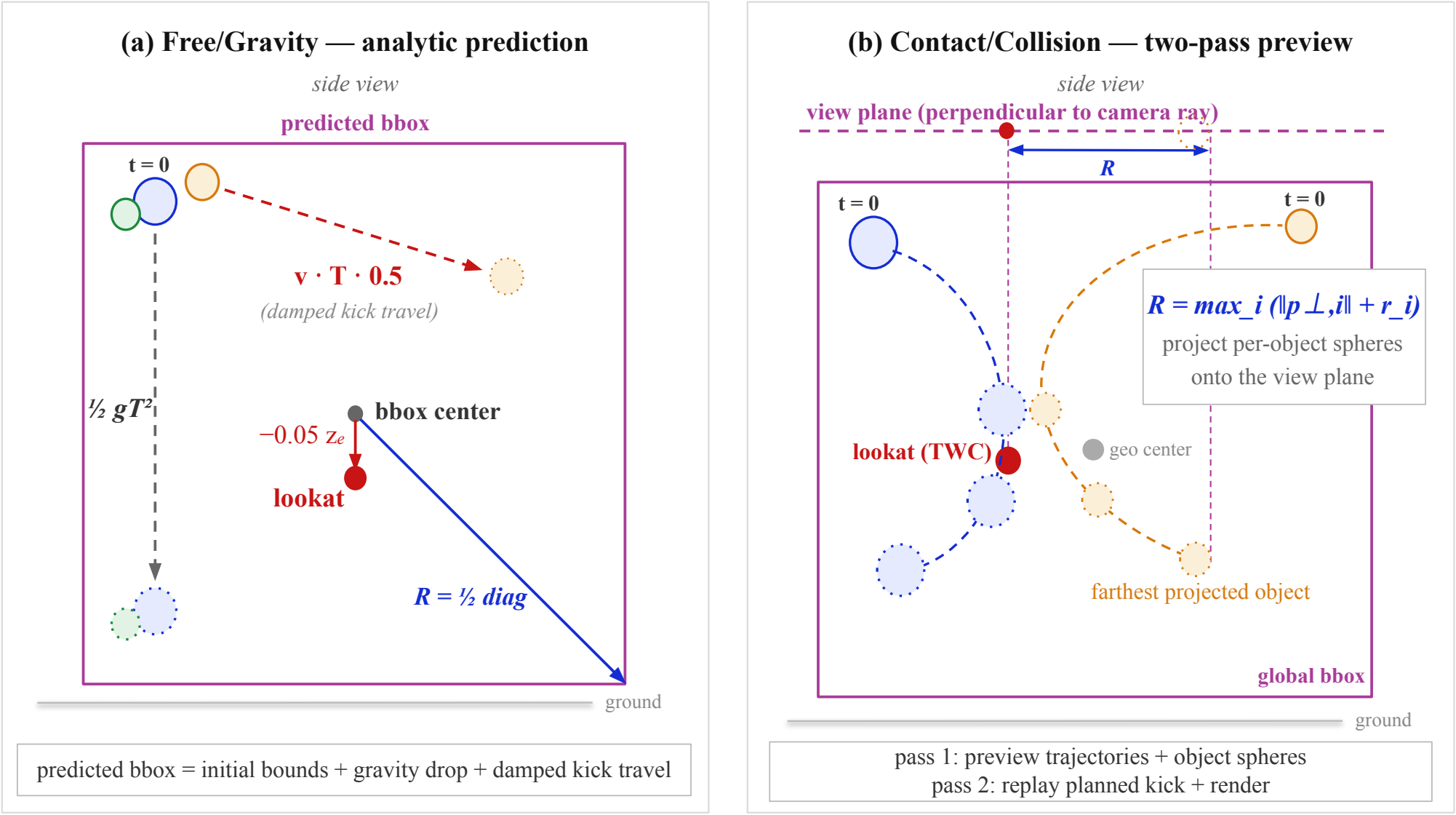}
\caption{%
    \textbf{Lookat point and scene-radius estimation}.
    \textbf{(a)} Free/Gravity scenes use an analytic proxy that expands the
    initial particle bounding box by gravity drop and damped kick travel; the
    lookat is the predicted bbox center with a small downward bias, and
    $R$ is half the bbox diagonal.
    \textbf{(b)} Contact/Collision scenes use a preview rollout to collect
    the actual trajectory bbox, time-weighted centroid, and per-object
    bounding spheres. The lookat is initialized from the time-weighted centroid
    and then recentered in the sampled camera view plane; $R$ is computed from
    projected per-object bounding spheres rather than from the raw AABB.
}
\label{fig:lookat_scene_radius}
\end{figure}

All scenarios share the same camera placement formula.
A random viewing angle is sampled with azimuth
$\theta \sim \mathcal{U}(0^\circ, 360^\circ)$ and elevation
$\varphi \sim \mathcal{U}(40^\circ, 70^\circ)$.
The camera distance is
\begin{equation}
  d \;=\; \frac{R}{\tan(\text{fov}/2)}
         \cdot (1 + m)
         \cdot j,
  \label{eq:cam_dist}
\end{equation}
where $R$ is the scene radius, $m$ is the margin,
$j \sim \mathcal{U}(\text{jitter range})$, and
$\mathrm{fov} = 30^\circ$ for all scenes.
All current patterns use $m = -0.08$, meaning the camera is placed
\emph{closer} than the minimum fully enclosing distance
(\cref{fig:camera_geometry}).
This deliberately allows objects to approach the frame edges,
producing tighter shots where objects occupy a larger portion of
the image.
What differs between families is how $R$ and the lookat point are
determined (\cref{fig:lookat_scene_radius}).

\paragraph{Free/Gravity: analytic trajectory prediction.}
Since Free/Gravity scenes do not involve planned object-object contact,
the generator uses a lightweight analytic proxy to estimate the trajectory
extent before recording. This proxy is not a full MPM rollout; it expands the
initial particle bounding box using gravity-induced vertical drop and a
damped estimate of kick-induced horizontal travel.
\begin{enumerate}
\item Dry-run the kick function with \texttt{dry\_run=True}:
      this consumes the same random numbers as a real kick
      (determining direction and speed)
      but does not modify particle velocities.
      The RNG state (Python, NumPy, PyTorch) is saved before the
      dry-run and restored afterward, so the subsequent real kick
      at frame~1 produces identical results.
\item Compute a conservative bounding box covering the expected trajectory.
      The vertical drop is estimated from the initial lower bound above the
      ground as
      $z_{\text{drop}} =
      \min(z_{\min}^{0} - z_{\text{ground}},\;\tfrac{1}{2}gT^2)$.
      Horizontal travel is estimated as
      $\Delta_{\text{xy}} = v_{\text{kick}} T \cdot 0.5$ along the
      previewed kick direction, where the factor $0.5$ is an empirical damping
      estimate.
\item The lookat point is placed at the bounding-box center,
      shifted downward by $0.05 \times z_{\text{extent}}$
      to bias toward where objects will be after falling.
\item $R$ is set to half the bounding-box diagonal.
\end{enumerate}

\paragraph{Contact/Collision: two-pass preview.}
Post-collision trajectories depend on exact collision geometry and cannot
be predicted analytically.
The camera must observe the actual trajectory before placing itself.

\medskip
\noindent\textit{Pass~1---preview simulation (no rendering):}
\begin{enumerate}
\item Save the complete RNG state (Python, NumPy, PyTorch).
\item Run one initial solver step (settle), then apply the actual kick
      and simulate for all remaining steps.
\item At each frame, extract lightweight per-particle position and
      active mask.
      Accumulate:
      (a)~the global particle bounding box
          (element-wise min/max across all frames),
      (b)~a time-weighted centroid
          (mean active particle position, averaged over frames), and
      (c)~per-object bounding spheres
          (centroid $+$ max radius from centroid) at every frame.
\item Record the kick parameters for replay.
\end{enumerate}

\noindent\textit{Camera placement (between passes):}
\begin{enumerate}
\item Reset the simulation scene and restore the saved RNG state.
\item Re-apply any position shifts that occurred during the preview
      (scene reset undoes particle positions but the shifts must be
      preserved for the replay to match).
\item Set the lookat point to the time-weighted centroid, clamped inside
      the global bounding box.
      Then recenter: project all per-object bounding spheres onto the
      camera's view plane (using the sampled $\theta, \varphi$),
      compute the center of their projected 2D extent,
      and shift the lookat in the view plane to center this extent.
      The shift magnitude is clamped to prevent the lookat from drifting
      outside the bounding box.
\item Compute $R$ by projecting per-object bounding spheres onto the
      image plane.
      For each sphere,
      $\text{effective\_perp} = \lVert\mathbf{p}_\perp\rVert + r_i$,
      and $R = \max_i\,\text{effective\_perp}$.
      This is tighter than projecting the 8 AABB corners because it
      tracks actual object envelopes rather than the worst-case
      axis-aligned box.
\end{enumerate}

\noindent\textit{Pass~2---recorded simulation (with rendering):}
\begin{enumerate}
\item Run one initial solver step (same settle as the preview).
\item At frame~1, replay the saved kick parameters---the recorded
      linear velocity, angular velocity, and position shifts are
      applied verbatim with no resampling.
\item Run the full simulation with rendering enabled, writing
      RGB, depth, segmentation, camera parameters, particle positions, object identifiers, optional partial point clouds, and criticality labels to the output HDF5.
\end{enumerate}

\paragraph{Camera profile parameters.}
\Cref{tab:cam_profiles} lists the margin and distance jitter for each
pattern.
The simultaneous pattern uses a slightly higher jitter lower bound
(1.01 vs.\ 1.00) to provide additional room for scattered collision debris.

\begin{table}[H]
\centering
\caption{Per-pattern camera profile parameters.}
\label{tab:cam_profiles}
\small
\begin{tabular}{@{}lcc@{}}
\toprule
Pattern & Margin & Dist jitter \\
\midrule
free\_fall      & $-0.08$ & $(1.00,\; 1.04)$ \\
projectile     & $-0.08$ & $(1.00,\; 1.04)$ \\
spin\_dominant  & $-0.08$ & $(1.00,\; 1.03)$ \\
direct\_hit     & $-0.08$ & $(1.00,\; 1.03)$ \\
glancing       & $-0.08$ & $(1.00,\; 1.03)$ \\
simultaneous   & $-0.08$ & $(1.01,\; 1.04)$ \\
\bottomrule
\end{tabular}
\end{table}

\subsubsection{Partial Point Cloud}
\label{app:partial_pcd}

At each frame, the generator queries the primary camera's renderer for a
world-frame point cloud using \texttt{render\_pointcloud(world\_frame=True)}.
The returned point cloud is stored at the image resolution
$H \times W = 518 \times 518 = 268{,}324$ points per frame and then flattened.
A binary validity mask (\texttt{partial\_mask}) is computed by intersecting
the renderer's point-cloud mask with the segmentation map and keeping only
object pixels (\texttt{segmentation ID} $> 1$), thereby excluding the ground
plane and background. The resulting \texttt{partial\_points} are camera-visible
surface observations in world coordinates, not the full solver particle cloud.
Both \texttt{partial\_points} (float16) and \texttt{partial\_mask} (uint8) are
stored in the output HDF5.
The resolution is $H \times W = 518 \times 518 = 268{,}324$ points
per frame, stored as flat arrays.
A binary validity mask (\texttt{partial\_mask}) marks pixels belonging
to scene objects (segmentation ID $> 1$), excluding the ground plane
and background.
Both \texttt{partial\_points} (world-frame 3D coordinates, float16)
and \texttt{partial\_mask} (uint8) are stored in the output HDF5,
providing a camera-centric surface observation complementary to the
full solver particle state.

\subsubsection{HDF5 Output Modalities}
\label{app:hdf5_output}

Each generated sample is saved as \texttt{data.hdf5}.
\Cref{tab:hdf5_schema} lists all datasets and metadata attributes.
Velocity is collected per frame during simulation but is not written
to disk; downstream models requiring velocities must derive them from
the stored position sequence.

\begin{table}[H]
\centering
\caption{HDF5 output schema. $T$: number of frames; $H{\times}W$: image
resolution ($518{\times}518$); $N$: number of particles (subsampled
solver buffer); $HW = H{\times}W$.
Multi-camera variants are stored with a \texttt{\_cam$k$} suffix on
each dataset name.\textsuperscript{$\dagger$}}
\label{tab:hdf5_schema}
\small
\begin{tabular}{@{}llll@{}}
\toprule
Dataset & Shape & Dtype & Description \\
\midrule
\multicolumn{4}{l}{\textit{Camera (primary)}} \\
\texttt{rgb}                     & $(T,H,W,3)$ & uint8   & RGB frames \\
\texttt{depth}                   & $(T,H,W,1)$ & float32 & Depth maps \\
\texttt{seg}                     & $(T,H,W,1)$ & uint8   & Segmentation maps \\
\texttt{extrinsics}              & $(T,4,4)$   & float32 & Camera extrinsic matrices \\
\texttt{intrinsics}              & $(T,3,3)$   & float32 & Camera intrinsic matrices \\
\midrule
\multicolumn{4}{l}{\textit{Particles}} \\
\texttt{pos}                     & $(T,N,3)$   & float16 & Solver particle positions \\
\texttt{object\_id}              & $(N,)$      & int32   & Per-particle object index ($-1$ = inactive/padding) \\
\midrule
\multicolumn{4}{l}{\textit{Partial point cloud (optional)}} \\
\texttt{partial\_points}         & $(T,HW,3)$  & float16 & Camera-visible surface points (world frame) \\
\texttt{partial\_mask}           & $(T,HW)$    & uint8   & Validity mask (1\,=\,object pixel, 0\,=\,background) \\
\midrule
\multicolumn{4}{l}{\textit{Criticality labels}} \\
\texttt{crit\_mask}              & $(T,)$      & uint8   & Binary critical-frame indicator \\
\texttt{crit\_halo\_weights}     & $(T,)$      & float32 & Soft temporal halo weights $\in[0,1]$ \\
\midrule
\multicolumn{4}{l}{\textit{\texttt{/meta} group attributes}} \\
\texttt{T}, \texttt{H}, \texttt{W}, \texttt{Nmax}
                                 & ---         & int     & Sequence and array dimensions \\
\texttt{fps}, \texttt{num\_cams} & ---         & int     & Frame rate; number of cameras \\
\texttt{cam\_pos}, \texttt{cam\_lookat}
                                 & ---         & float[3]& Camera position and lookat point \\
\texttt{cam\_fov}, \texttt{cam\_dist}
                                 & ---         & float   & Field of view (deg); camera distance \\
\texttt{scene\_radius}, \texttt{scene\_center}
                                 & ---         & float   & Scene framing parameters \\
\texttt{scenario\_family}, \texttt{scenario\_pattern}
                                 & ---         & str     & Scenario identifiers \\
\texttt{obj$i$\_E}, \texttt{obj$i$\_nu}, \texttt{obj$i$\_rho}
                                 & ---         & float   & Per-object material parameters \\
\texttt{obj$i$\_von\_mises\_yield\_stress}
                                 & ---         & float   & Yield stress (elastoplastic objects only) \\
\bottomrule
\end{tabular}
\begin{minipage}{\linewidth}
\smallskip
\footnotesize
$^\dagger$ Additional cameras are stored with a \texttt{\_cam$k$} suffix,
e.g.\ \texttt{rgb\_cam1}, \texttt{extrinsics\_cam1}, etc.
\end{minipage}
\end{table}

\subsection{Criticality Scoring}
\label{app:criticality}

Each sample is automatically labeled with per-frame criticality scores
that identify frames where significant physical events occur
(collisions, large deformations, volume compression).
These labels are stored as \texttt{crit\_mask} and
\texttt{crit\_halo\_weights} in the output HDF5.

\paragraph{Input signals.}
Five per-frame scalar metrics are extracted from the MPM solver's
internal state---the velocity gradient $\mathbf{C}$,
deformation gradient $\mathbf{F}$, and plastic Jacobian $J_p$
(\cref{tab:crit_metrics}).

\begin{table}[H]
\centering
\caption{Per-frame criticality metrics.}
\label{tab:crit_metrics}
\small
\begin{tabular}{@{}lll@{}}
\toprule
Metric & Formula & Physical meaning \\
\midrule
C\_norm          & $\overline{\lVert\text{sym}(\mathbf{C})\rVert_F}$
                 & Strain rate magnitude \\
C\_comp\_rate    & $\max\!\bigl(0,\;-\overline{\text{tr}(\text{sym}(\mathbf{C}))}\bigr)$
                 & Volume compression rate \\
F\_strain        & $\overline{\lVert\mathbf{F} - \mathbf{I}\rVert_F}$
                 & Cumulative deformation from rest \\
J\_dev           & $\overline{|J_p - 1|}$
                 & Volume change from reference \\
J\_comp\_strength & $\max\!\bigl(0,\;1 - \min(J_p)\bigr)$
                 & Worst-case compression \\
\bottomrule
\end{tabular}
\end{table}

\paragraph{Normalization.}
Each metric is z-normalized using an online EMA mean $+$ EMA MAD
(exponential moving average of the mean absolute deviation,
$\beta = 0.98$), then smoothed with a 5-frame moving average.
This makes the score adaptive to per-sample energy scales rather than
relying on fixed thresholds.

\paragraph{Dual-head fusion.}
The five z-scores are combined into two heads and fused:
\begin{align}
  h_{\text{imp}}  &= 0.5\,z_1 + 0.7\,z_2 + 0.8\,z_5, \label{eq:h_imp} \\
  h_{\text{def}}  &= 0.7\,z_3 + 0.3\,z_4, \label{eq:h_def} \\
  c               &= \max\!\bigl(0,\;
                      0.65\,h_{\text{imp}} + 0.35\,h_{\text{def}}\bigr).
                      \label{eq:crit_fusion}
\end{align}
The impulse head responds to sudden contact events;
the deformation head responds to sustained shape change.

\paragraph{Binarization.}
\texttt{crit\_mask} is produced by hysteresis thresholding:
a frame becomes critical when the fused score exceeds
$\tau_{\text{hi}}$ (90th percentile of the first 30 warmup frames)
and stays critical until it drops below
$\tau_{\text{lo}}$ (75th percentile).
This avoids rapid on/off flickering around a single threshold.

\paragraph{Temporal halo.}
\texttt{crit\_halo\_weights} provides a soft $[0, 1]$ weight around
each critical frame via exponential decay:
\begin{equation}
  w(t) = \exp\!\Bigl(-\frac{|t - t_{\text{crit}}|}{\tau}\Bigr),
  \qquad \tau = 3.0,\quad K = 8\text{ frames half-width}.
  \label{eq:halo}
\end{equation}

\paragraph{Overflow protection.}
MPM simulations can produce numerically unstable particles
(e.g., extreme deformation gradients).
Three layers of protection prevent these from corrupting the score:
(1)~\textit{Particle explosion filter}:
per-frame, any particle with
$\max|F_{ij}| > 10^6$ or $\max|C_{ij}| > 10^6$ is excluded from
metric computation.
(2)~\textit{Frobenius norm clamping}:
elements are clamped to $\pm 10^{18}$ before computing
$\mathbf{A}\cdot\mathbf{A}$,
preventing float32 overflow at ${\sim}3.4 \times 10^{38}$.
(3)~\textit{EMA skip $+$ z-score clamping}:
non-finite values (NaN/Inf) are skipped in the EMA update;
final z-scores are clamped to $[-50, 50]$.

\section{Experiment Configuration Details}
\label{sec:experiment_config}

\subsection{Experiment Setup}

All models are trained on the same dataset and evaluated on held-out subsets.
The input consists of $H{=}7$ historical frames with stride~10, and the task is to predict the next frame.

Each model predicts a per-point velocity $\mathbf{v}\in\mathbb{R}^{3}$, and the next-frame position is reconstructed via Euler integration:
\begin{equation}
  \hat{\mathbf{x}}_{t+1} = \mathbf{x}_t + \Delta t \cdot \mathbf{v}_{\text{pred}}.
\end{equation}

We supervise the predicted positions using a Smooth-$\ell_1$ loss with $\beta{=}0.01$:
\begin{equation}
  \mathcal{L} = \mathrm{SmoothL1}_{\beta}\!\bigl(\hat{\mathbf{x}}_{t+1},\;\mathbf{x}_{t+1}^{\text{GT}}\bigr).
\end{equation}

Unless otherwise specified, all models are trained using AdamW ($\beta_1{=}0.9$, $\beta_2{=}0.999$), \texttt{bf16} mixed precision (AMP), gradient clipping (max-norm~1.0), and seed~42.
Each epoch samples 2,000 training windows.

\subparagraph{Full Points Training.}
In the full-point setting, every history frame contains the same set of $N$
simulated particles, with one-to-one correspondence preserved across different frames. Within a minibatch, samples may have
different $N$, so points are zero-padded to the per-batch maximum
$N_{\max}$ during collation; the resulting validity mask is True for all
real particles and False only for inter-sample padding. Supervision is
applied to every real point against its ground-truth position at $t{+}1$,
which is always available because particles are fully observed throughout
the trajectory.

\subparagraph{Visible Points Training.}
In the visible-point setting, each history frame independently retains
only particles whose visibility flag is True at that frame, simulating the
realistic regime where a camera observes a partial point cloud per
timestep. Per-frame visible counts $N_t$ vary, so each frame is
zero-padded to the per-sample maximum
$N_{\max}^{\text{(s)}}=\max_{t}N_{t}$ before being stacked into
$[H, N_{\max}^{\text{(s)}}, 3]$. Crucially, there is \emph{no
correspondence across frames}: particles $i$ in different history frames
refers to different real particles. Supervision is paired with the visible particles of the
\emph{last} history frame ($t$): their ground-truth $t{+}1$ positions are
queried from the underlying full simulation trajectory , and the loss mask is True only for those last-frame
visible particles. 

\subparagraph{Evaluation.}
We evaluate on held-out subsets that span eight scenario
categories,
treating each category as an evaluation domain. To remove sampling
variance and enable strict cross-method comparison, we use a fixed
\emph{deterministic, sequential} window sampler rather than the random
sampler used at training time: within each domain, every $(C{+}1)$-frame
window of every scene is enumerated in canonical
order, and the same global random seed is reused across all methods so
that the tuple $(\text{domain},\,\text{batch\_idx},\,\text{sample\_idx})$
maps to the \emph{identical} input window for every model. This makes the
reported numbers directly paired at the sample level.

We allocate a total budget of 50{,}000 evaluation windows across the
eight domains \emph{proportionally} to their underlying dataset sizes,
batched at size~50. The historical context length
$H{=}7$ and frame stride match the training configuration. At inference
we use the same Euler-integration prediction head
$\hat{\mathbf{x}}_{t+1} = \mathbf{x}_t + \Delta t\cdot \mathbf{v}_{\text{pred}}$
with $\Delta t{=}1$, applied without gradient and under
\texttt{bf16} AMP.

\subsection{Baseline Backbone Variants}

\paragraph{PTv3 (Pointcept PTv3m1).}
We use the Pointcept PTv3m1 base configuration with a 5-stage encoder and 4-stage U-Net decoder.
Patch sizes follow the default setting:
enc\_patch\_size = (48,48,48,48,48),
dec\_patch\_size = (48,48,48,48),
and dec\_channels  = (64,64,128,256).
The input feature dimension is $H{\cdot}3{=}21$, and the decoder outputs 64-dimensional per-point features.

\paragraph{Sonata (Pointcept PTv3m2-Sonata).}
We adopt the point\_transformer\_v3m2\_sonata configuration with a larger encoder--decoder architecture following the Sonata pre-training setup.
The input and output dimensions match PTv3, but model capacity is increased.

\paragraph{PointWorld.}
We use the official PointWorld sliding-window pipeline with context horizon~7, prediction horizon~1, and window size~8.
We convert our dataset into the required WebDataset format and zero-fill missing modalities.
The backbone uses a PTv3-based encoder with patch size 256 and predictor dimension 256, producing 64-dimensional per-point features.

\paragraph{PGND (Particle--Grid Neural Dynamics).}
We use the official PGND architecture. A PointNet encoder over $6H{=}42$ channels per particle (position and velocity at each of the $H$ frames) produces a 64-dim global feature.
We disable the table prior and gripper forcing for our object-centric setting.

\paragraph{Any4D.}
We use the official Any4D feed-forward multi-view transformer, feeding $H$ history frames as RGB-D input and extracting the allocentric scene-flow head to obtain per-point 3D velocity estimates.
The egocentric camera-extrinsic head is disabled since our setting operates on point clouds with known camera parameters.

\subsection{Prediction Head}

We adopt the scene flow head built on top of the backbone features for our scene flow baseline.

For PTv3 and Sonata:
\[
\text{LayerNorm}(64) \to \text{Linear}(64{\to}256) \to \text{GELU} \to \text{Linear}(256{\to}3).
\]

For PointWorld:
\[
\text{MLP}(64{\to}128{\to}128) \to \text{Linear}(128{\to}3),
\]
with the final layer initialized using scaled Kaiming-normal weights ($0.1\times$) and zero bias.

For PGND, a grid-conditioned NeRF decoder replaces the per-point MLP: the global feature conditions every voxel of a $50^{3}$ grid ($dx{=}0.02$), and a 2-layer MLP (hidden size 64) with positional-encoded voxel coordinates predicts per-voxel 3D velocities that are scattered back to particles by voxel index.

\subsection{Optimization Details}

Unless otherwise noted, models are trained with learning rate $10^{-4}$ and weight decay $10^{-4}$.

\begin{itemize}
    \item \textbf{PTv3:} batch size 80, trained for 1200 epochs with early stopping.
    \item \textbf{Sonata:} batch size 40, trained for 1200 epochs.
    \item \textbf{PointWorld:} batch size 8, weight decay $0.01$, trained for 1200 epochs.
    \item \textbf{PGND:} batch size 128 (64 for the partial-view variant), material network learning rate $5{\times}10^{-5}$ with gradient-norm clipping at $0.1$ and position loss weight $\lambda_x{=}100$.
    \item \textbf{Any4D:} batch size 20, trained for 900 epochs with early stopping.

\end{itemize}

\section{Experiments compute resources}
\label{sec:appendix_compute_resources}
We conduct all experiments on AMD Instinct MI300 * 8. A single-seed training for DELPHI takes approximately 2 days.


\end{document}